\pdfoutput=1

\documentclass[10pt,twocolumn,letterpaper]{article}

\usepackage[pagenumbers]{cvpr} %

\usepackage{amsmath,amssymb,bm,mathtools}
\usepackage{booktabs,multirow,array}
\usepackage{colortbl}%
\definecolor{ours}{rgb}{0.910,0.941,0.980}
\usepackage{graphicx}

\definecolor{cvprblue}{rgb}{0.21,0.49,0.74}
\usepackage{algorithm}\usepackage[noend]{algpseudocode}
\usepackage{microtype}\usepackage{tcolorbox}\usepackage{tabularx}
\usepackage[pagebackref,breaklinks,colorlinks,allcolors=cvprblue]{hyperref}
\AtBeginDocument{\Crefname{figure}{Fig.}{Figs.}\Crefname{table}{Tab.}{Tabs.}\Crefname{equation}{Eq.}{Eqs.}}
\AtBeginDocument{\crefname{appendix}{Sec.}{Secs.}\Crefname{appendix}{Sec.}{Secs.}%
  \crefname{subappendix}{Sec.}{Secs.}\Crefname{subappendix}{Sec.}{Secs.}}
\makeatletter
\renewcommand\paragraph{\@startsection{paragraph}{4}{\z@}{1.0ex \@plus .1ex \@minus .2ex}{-1em}{\normalfont\normalsize\bfseries}}
\def\cvprsection{\@startsection{section}{1}{\z@}{-7pt plus -0.5pt minus -2pt}{4pt}{\large\bf}}
\def\cvprsubsection{\@startsection{subsection}{2}{\z@}{-5pt plus -0.5pt minus -1pt}{3pt}{\elvbf}}
\makeatother
\DeclareRobustCommand{\fillend}{{\parfillskip=0pt plus 0.25\linewidth\par}}

\newcommand{\nrheader}{Method & MUSIQ$\uparrow$ & MANIQA$\uparrow$ & CLIP+$\uparrow$ & TOPIQ$\uparrow$ & LIQE$\uparrow$ & Q-Align$\uparrow$ & Hyper$\uparrow$ \\}
\newcommand{\nrabbr}{CLIP+, TOPIQ and Hyper denote CLIPIQA+, TOPIQ-NR and HyperIQA, respectively.}

\def\confName{CVPR}
\def\confYear{2027}

\newcommand{\ours}{ScaleSR}

\newif\ifdraftmarkers
\draftmarkersfalse
\definecolor{mkexp}{rgb}{0.80,0.10,0.10}
\definecolor{mkunsure}{rgb}{0.85,0.45,0.00}
\definecolor{mkalt}{rgb}{0.10,0.30,0.80}

\newcommand{\by}{\mathbf{y}}        %
\newcommand{\bx}{\mathbf{x}}        %
\newcommand{\bd}{\mathbf{d}}        %
\newcommand{\pred}{\hat{\mathbf{x}}} %
\newcommand{\net}{F_\theta}
\newcommand{\win}{\mathcal{W}}
\newcommand{\tstar}{t^{\star}}
\newcommand{\Llow}{\mathcal{L}_{\mathrm{low}}}
\newcommand{\Lper}{\mathcal{L}_{\mathrm{per}}}
\newcommand{\Ladv}{\mathcal{L}_{\mathrm{adv}}}
\newcommand{\Lcons}{\mathcal{L}_{\mathrm{cons}}}
\newcommand{\Lstep}{\mathcal{L}_{\mathrm{step}}}   %
\DeclareMathOperator{\softmax}{softmax}
\DeclareMathOperator{\clip}{clip}

\title{\ours{}: Tiling-Free 4K Super-Resolution via Scale-Aligned\\One-Step Pixel Diffusion}

\author{Jiangang Wang$^{1}$\quad Wenqi Ren$^{1}$\quad Yuning Cui$^{2}$\quad Shangquan Sun$^{3}$\quad Xiaochun Cao$^{1}$\\
{\normalsize $^{1}$Sun Yat-sen University\quad $^{2}$Technical University of Munich\quad $^{3}$Nanyang Technological University}\\
{\small\tt wangjg33@mail2.sysu.edu.cn}}

\begin{document}
\maketitle
\begin{abstract}
Pretrained diffusion priors drive most recent progress in real-world image super-resolution (Real-ISR).
However, pretrained backbones operate at a limited native resolution, and direct 4K training suffers from prohibitive computational cost and data scarcity. Consequently, Real-ISR models are fine-tuned only on small patches, leaving a train--test scale mismatch when restoring a whole 4K image.
Most existing methods work around this mismatch with tiled inference, which processes each tile at the training scale. The price is that the model runs separately on every tile without cross-region interaction and repeats computation in overlapping areas.
In this paper, we propose \ours{}, a one-step pixel diffusion transformer that resolves this scale mismatch inside the network to restore whole 4K images without tiling.
Specifically, Scale Localized Restoration confines self-attention to sliding windows at the training scale and derives the resolution-dependent noise-scale condition from the window rather than the full image.
To further improve restoration quality on whole 4K images, Inter View Prediction Matching trains on pairs of overlapping views and encourages their predictions to agree in the shared region.
At the output stage, Variable Euler Step replaces the full Euler step of one-step $x$-prediction with an adaptive step size across frequency bands and spatial positions.
Extensive experiments show that \ours{}, fine-tuned only on $512\times512$ patches, achieves leading perceptual quality from $512\times512$ to 4K and restores a $4096\times4096$ image $3.8\times$ faster than one-step VOSR. Beyond 4K, a single GPU suffices to restore a whole $10240\times10240$ image in one forward pass.
The project page is available at \url{https://w-jg.github.io/ScaleSR/}.\fillend
\end{abstract}

\begin{figure*}[t]
\centering
\includegraphics[width=\textwidth]{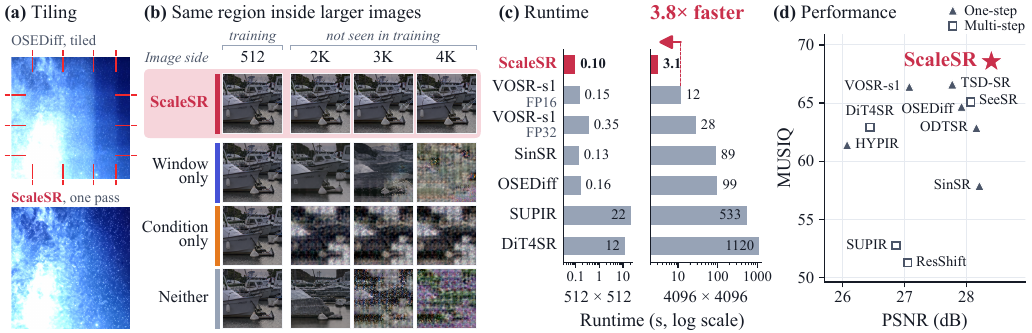}
\caption{\textbf{\ours{} restores whole 4K images without tiling, faster than all baselines and with leading perceptual quality.} (a) Tiled OSEDiff leaves seams at its latent tile borders, marked by red ticks, whereas \ours{} restores the whole $4096\times4096$ image in a single forward pass. (b) The same $512\times512$ region, restored inside images whose side grows from 512 pixels, the training size, to 4096 pixels, keeps its quality only with both parts of SLR and loses it at larger sizes with the window only, the condition only, or neither. (c) Runtime of all methods in half precision on one A100 GPU, on a log scale. VOSR is also shown in FP32, the default of its code. \ours{} is the fastest at both sizes and $3.8\times$ faster than one-step VOSR at $4096\times4096$. (d) On DRealSR, \ours{} achieves the highest PSNR and MUSIQ among all methods.\fillend}
\label{fig:teaser}
\end{figure*}
\section{Introduction}\label{sec:intro}

Real-world image super-resolution (Real-ISR) aims to recover a high-resolution, high-quality (HQ) image with realistic details from a low-resolution, low-quality (LQ) input whose degradation is complex and unknown.
Since pretrained text-to-image diffusion models offer strong generative priors, they have become the mainstream paradigm for this task.
Early methods exploit the prior through multi-step sampling~\cite{stablesr2024wang,diffbir2024lin,pasd2024yang,seesr2024wu,supir2024yu}, whereas recent ones distill it into a one-step model~\cite{osediff2024wu,s3diff,pisasr2025sun,tsdsr2024dong,omgsr}. Meanwhile, as 4K cameras and displays become common, Real-ISR is increasingly expected to deliver outputs at 4K and beyond.

However, scaling these diffusion-based Real-ISR models to 4K is non-trivial. Pretrained diffusion backbones are typically built around a limited native resolution.
Real-ISR fine-tuning is also performed on small patches, as training directly at 4K is computationally expensive and high-quality 4K data are hard to obtain~\cite{op4ksr2026deng}.
We refer to this gap between the training resolution and the target test resolution as the train--test scale mismatch. As shown in \cref{fig:teaser}(b), directly applying a model fine-tuned on small patches to a whole 4K image fails, and the restoration loses quality as the image grows.\fillend

To restore images at 4K, existing methods typically rely on tiled inference~\cite{multidiffusion}, which splits the image into overlapping tiles within the training resolution, restores each tile separately, and blends the results.
By keeping each tile at the training scale, tiling avoids this scale mismatch and preserves the local restoration quality.
However, this comes at a substantial computational cost.
The model must be run separately on every tile, overlapping regions are computed multiple times, and the total cost therefore grows with both the tile count and the overlap ratio.
Moreover, each tile is restored independently, so tile borders can remain visible as seams even after overlap blending, as shown in \cref{fig:teaser}(a).
These limitations raise a natural question: \emph{can a model fine-tuned on small patches restore a whole 4K image without tiling, in a single forward pass?}\fillend

Rather than dividing the image into separate tiles, we preserve the training scale inside the network by aligning its scale-sensitive operations with the training resolution, while features still propagate continuously across the full 4K image. This allows the network to restore the whole 4K image in a single forward pass with spatial continuity and high fidelity.\fillend

Following this design, we propose \ours{}, a one-step pixel diffusion transformer~\cite{sensenova} that restores whole 4K images without tiling by aligning its internal computation with the training scale.
Operating in pixel space, it also avoids the heavy memory overhead of 4K VAE encoding and decoding.
Specifically, Scale Localized Restoration (SLR) confines self-attention to sliding windows at the training scale and derives the resolution-dependent noise-scale condition from the local window rather than the full image, while keeping attention complexity linear in pixel count.
To further improve whole-image restoration, Inter View Prediction Matching (IVPM) trains on pairs of overlapping views of the same degraded image and encourages their low-frequency predictions to agree in the shared region.
At the output stage, Variable Euler Step (VES) generalizes the full Euler step that one-step $x$-prediction~\cite{jit} takes everywhere to a step size per frequency band and spatial location.
A full step takes the prediction as the output, and a shorter step keeps part of the input.
Restoring the whole image in a single forward pass, \ours{} is $5.3\times$ faster than overlap-blended tiled inference of the same model with $3.5\times$ fewer FLOPs.
It is also the fastest of all 12 baselines at both $512\times512$ and 4K (\cref{fig:teaser}(c), \cref{supp:tab:runtime}), although its 8.2B generator is larger than that of every baseline except ODTSR, and it needs neither a VAE nor tiling.
On DRealSR, it achieves the highest PSNR and MUSIQ (\cref{fig:teaser}(d), \cref{tab:main}).\fillend
Our contributions are summarized as follows:\fillend

\begin{itemize}
    \setlength{\itemsep}{1pt}
    \item We propose \ours{} and SLR to resolve the train--test scale mismatch inside the network, pairing sliding-window attention with window-matched noise-scale conditioning so that a model fine-tuned on small patches restores a whole 4K image in a single forward pass.\fillend
    \item We introduce IVPM and VES, which further improve whole-image restoration through cross-view low-frequency consistency and adaptive Euler stepping.
    \item Extensive experiments show that \ours{} achieves leading perceptual quality from $512\times512$ to 4K and is faster than all baselines. At $4096\times4096$, it is $3.8\times$ faster than one-step VOSR while scoring higher on 11 of 12 metrics. A single GPU suffices to restore a whole $10240\times10240$ image in one forward pass.\fillend
\end{itemize}

\section{Related Work}\label{sec:related}

\noindent\textbf{Diffusion models.}
Diffusion models generate an image by gradually denoising Gaussian noise~\cite{diffusion2015sohl,score2019song,ddpm2020ho}.
For efficiency, latent diffusion models denoise in the latent space of a VAE, which makes high resolution affordable~\cite{ldm2022rombach,sdxl2024podell}.
However, the reconstruction error of the VAE bounds the quality of the generated image.
Diffusion models therefore return to pixel space and generate the image end to end~\cite{simplediffusion2023hoogeboom,sid22024hoogeboom}.
Independently of this choice, the transformer replaces the U-Net as the backbone~\cite{dit2023peebles} and, trained with flow matching~\cite{flowmatching2023lipman,rectifiedflow2023liu}, scales to large text-to-image models~\cite{sd32024esser,flux2024}.
Pixel diffusion transformers join the two developments and generate in pixel space with a transformer backbone~\cite{jit,pixeldit2025yu,pixnerd2025wang,iris3b2026cai,epg2025lei}.
Unified multimodal transformers add image understanding to such a model, so that a single model both understands and generates images in pixel space~\cite{sensenova,hidreamo1,pixelumm2026wei}.
\ours{} realizes the one-step restoration of whole 4K images in a single forward pass with one such unified pixel diffusion transformer.\fillend

\noindent\textbf{Diffusion-based Real-ISR.}
Diffusion-based Real-ISR develops from multi-step to one-step methods, and from latent space to pixel space.
Multi-step methods use a pretrained text-to-image model as a generative prior and condition its sampling on the LQ image through a control module~\cite{stablesr2024wang,diffbir2024lin,pasd2024yang,seesr2024wu,supir2024yu,dreamclear2024ai,dit4sr2025duan}.
Some of them additionally extract semantic prompts from the LQ image as auxiliary guidance~\cite{pasd2024yang,seesr2024wu,supir2024yu}.
Because this sampling takes many steps, one-step and few-step methods follow, which distill the trajectory of a multi-step teacher~\cite{sinsr2024wang,fluxsr2025li}, apply score distillation~\cite{osediff2024wu,pisasr2025sun,tsdsr2024dong,fidesr2026kim}, or rely on adversarial training~\cite{addsr2024xie,s3diff,adcsr2025chen,hypir2025lin,odtsr2025fang,allosr2026wang}.
These methods work in the latent space of a VAE, which bounds the fidelity of the restored image and becomes a memory bottleneck at high resolution~\cite{gendrpix}.
For this reason, a recent line of work builds one-step models in pixel space, without a VAE~\cite{gendrpix,pixelir}.
These latent- and pixel-space methods learn restoration on small patches and face a train--test scale mismatch when applied to whole 4K images.
\ours{} aligns the scale inside a one-step pixel model to restore a whole 4K image in a single forward pass.\fillend

\noindent\textbf{High-resolution restoration.}
Beyond their training resolution, diffusion models tend to generate repeated objects and distorted structures~\cite{scalecrafter,hidiffusion,variablesize}, which analyses of diffusion transformers trace to attention spread over more positions~\cite{tide,ultraimage} and to a signal-to-noise ratio that changes with the resolution~\cite{imax}.
Generators compensate for the latter with a shifted timestep schedule~\cite{sd32024esser} or a resolution-dependent noise scale~\cite{sensenova}.
Existing methods handle images beyond the training size in three ways.
Tiled inference keeps every region within the training resolution~\cite{multidiffusion,infscenesr2026sun}, also when the tiles are guided by prompts~\cite{tiledprompts,dreamsr} or attend to earlier tiles~\cite{infdit}.
Whole-image methods keep the computation tractable with compressed latents, alone~\cite{op4ksr2026deng} or with linear attention~\cite{linearsr,sanasr}, and heavier compression risks discarding details~\cite{gendrpix}.
The third way keeps the training scale inside the network.
TLC~\cite{tlc2022chu} converts the global operations of a patch-trained model into local ones at test time, because their statistics differ on whole images, and local attention restricts each position to a neighborhood~\cite{nat,seedvr2,clear,freeswim}, which CLEAR~\cite{clear} combines with disabling the resolution-aware timestep shift.
\ours{} follows this way and keeps both the attention span and the noise-scale condition at the training scale, with a sliding window and a noise-scale condition computed from the attention window.\fillend

\section{Method}\label{sec:method}
\begin{figure*}[t]
\centering
\includegraphics[width=\textwidth]{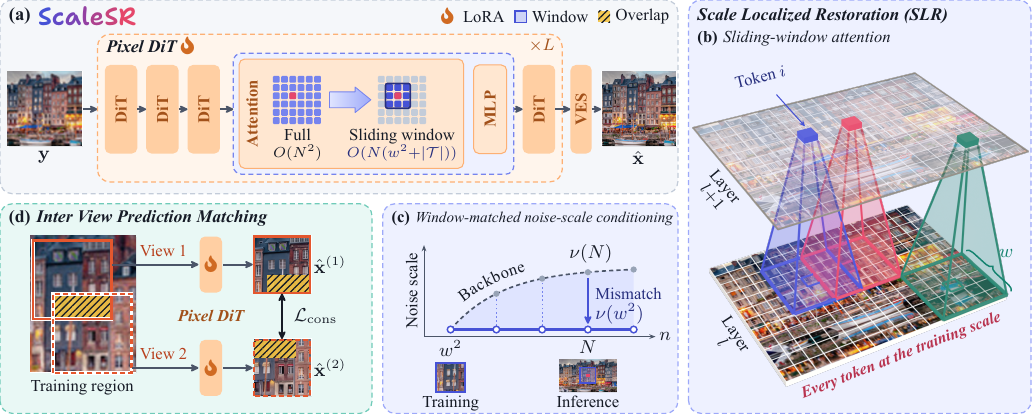}%
\caption{\textbf{Overview of \ours{}.} (a) A pixel diffusion transformer with LoRA restores the whole input $\by$ in a single forward pass. Its full attention, $O(N^2)$, is replaced by sliding-window attention, $O(N(w^2+|\mathcal{T}|))$, and VES forms the output $\pred$. (b) SLR gives every token its own sliding window in every layer, shown for layers $l$ and $l{+}1$, so every token stays at the training scale. (c) The noise-scale condition $\nu(N)$ of the backbone at inference differs from $\nu(w^2)$ in training, and window-matched noise-scale conditioning uses $\nu(w^2)$ instead. (d) In training, IVPM restores two overlapping views of a training region and applies the loss $\Lcons$ on their overlap.\fillend}
\label{fig:overview}
\end{figure*}

\subsection{Preliminaries}\label{sec:prelim}

\noindent\textbf{Backbone.}
\ours{} is built on SenseNova-U1.5~\cite{sensenova}, a unified pixel diffusion transformer.
It generates the image directly in pixel space and uses no VAE.
Its generation branch represents the image as a grid of $N=H_t\times W_t$ tokens, one per $p\times p$ pixels, while its understanding branch, which we keep frozen, only encodes a fixed text prompt $c$ into text tokens.
In every layer, the generation token $i$ with query $\mathbf{q}_i$ attends to the text tokens $\mathcal{T}$ and to all generation tokens $\mathcal{I}$,
\begin{equation}
  \mathbf{o}_i=\softmax\!\Big(\tfrac{\mathbf{q}_i[K_{\mathcal{T}};\,K_{\mathcal{I}}]^{\top}}{\sqrt{d_k}}\Big)[V_{\mathcal{T}};\,V_{\mathcal{I}}],
  \label{eq:attn}
\end{equation}
where $K$ and $V$ are keys and values of dimension $d_k$, with positions encoded by rotary embeddings~\cite{rope}.
The model is trained with flow matching~\cite{flowmatching2023lipman} and predicts the clean image, which is known as $x$-prediction~\cite{jit}.
Besides the time, the backbone conditions every generation token on the image resolution through a resolution-dependent noise-scale embedding~\cite{sensenova}. It computes a normalized noise scale $\nu(n)$ from the number $n=N$ of generation tokens in the image and adds its embedding to that of the time.
We refer to this mechanism as noise-scale conditioning.

\noindent\textbf{One-step Real-ISR.}
Let $\bx,\by\in\mathbb{R}^{H\times W\times 3}$ denote the HQ image and the LQ image upsampled to the same size, with $H=pH_t$ and $W=pW_t$.
Following~\cite{omgsr,osediff2024wu}, we feed $\by$ to the generation branch at a fixed time $\tstar$ without added noise and take the prediction as the one-step output,
\begin{equation}
  \bd=\net(\by;\,\tstar,\,c),
  \label{eq:onestep}
\end{equation}
where $\net$ is the generation branch equipped with LoRA~\cite{lora} and $\bd\in\mathbb{R}^{H\times W\times 3}$ is its prediction, as shown in \cref{fig:overview}(a).
We fine-tune $\net$ only on small patches of $w\times w$ tokens, which are far smaller than a whole 4K image.\fillend

\subsection{Scale Localized Restoration}\label{sec:slr}
\begin{figure}[t]
\centering
\includegraphics[width=\linewidth]{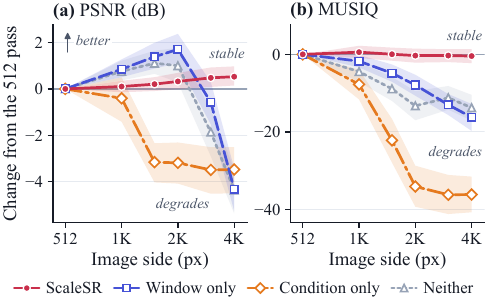}%
\caption{\textbf{Scale Localized Restoration across image sizes.} The same $512\times512$ region is restored inside images of growing side. Horizontal axis: side of the image, from 512 to 4096\,px. Vertical axis: change of the PSNR (a) and MUSIQ (b) of the region relative to its 512-px pass, up is better. Lines: SLR with both parts (\ours{}), with the window only, with the condition only, and with neither. Only with both parts does the region keep its quality up to 4096\,px. Mean over Syn4K-50. Shaded bands are 95\% bootstrap confidence intervals over the images.\fillend}
\label{fig:twoobs}
\end{figure}
In our backbone, two quantities scale with the image size. The attention of \cref{eq:attn} spans the whole image, and the noise-scale condition is computed from the token count of the whole image.
When a model fine-tuned on small patches is applied to a whole 4K image, both therefore differ from their values in training.
A restored region then loses quality as the image grows unless both are aligned, as shown in \cref{fig:teaser}(b).
Scale Localized Restoration (SLR) brings both back to the training scale, as shown in \cref{fig:overview}(b) and (c).
For the attention, we adopt existing sliding-window attention, which confines the attention among generation tokens to a window of the size of a training patch.
For the condition, we derive it from this window instead of the whole image, which we call window-matched noise-scale conditioning.
The same weights then restore a whole 4K image in a single forward pass, with every region processed at the training scale.\fillend

\noindent\textbf{Sliding-window attention.}
Local attention restricts the attention among generation tokens to a neighborhood~\cite{nat,hidiffusion,clear,seedvr2,freeswim}, and sliding-window attention centers this neighborhood on each token~\cite{nat,freeswim}.
For the token $i$ at row $r$ and column $u$ of the grid, it is the window of $w\times w$ generation tokens centered on it,
\begin{equation}
\begin{aligned}
  \win(i)&=[a_r,a_r{+}w)\times[a_u,a_u{+}w),\\
  a_r&=\clip\!\big(r-w/2,\,0,\,H_t-w\big),\\
  a_u&=\clip\!\big(u-w/2,\,0,\,W_t-w\big),
\end{aligned}
\label{eq:window}
\end{equation}
where $\clip(z,a,b)$ limits $z$ to $[a,b]$ and thereby shifts the window inward at the image border~\cite{nat,freeswim}.
In \cref{eq:attn}, the keys and values $K_{\win(i)}$ and $V_{\win(i)}$ of the window replace $K_{\mathcal{I}}$ and $V_{\mathcal{I}}$.
Every token thus has its own window, so the image is never divided, unlike in tiled inference, which cuts it into tiles that are restored separately and then fused.
The attention cost also drops from $O(N^2)$ to $O(N(w^2+|\mathcal{T}|))$, which is linear in the number of tokens $N$.\fillend

\noindent\textbf{Window-matched noise-scale conditioning.}
The noise-scale condition of the backbone describes the image that the model processes in one pass, and it implicitly takes this image to be everything a token attends to.
Under full attention the two coincide, so computing $\nu$ from the token count $N$ of the whole image is the right choice.
Sliding-window attention breaks this coincidence.
A token now works on the $w^2$ tokens of its window, yet its condition still describes an image of $N$ tokens.
On a 4K image, each token thus attends to content at the training scale under a condition that never occurs in fine-tuning, which is why confining the attention alone is not enough.
The condition should instead describe the extent a token actually attends to, so that the noise-scale condition follows the attention span.
Window-matched noise-scale conditioning realizes this principle by computing the normalized noise scale from the window of each token,
\begin{equation}
  \nu_i=\nu\big(|\win(i)|\big)=\nu(w^2)\quad\text{instead of}\quad\nu(N).
  \label{eq:wmc}
\end{equation}
Since the window has the size of a training patch, every token receives at any image size exactly the condition it receives in training.
The change acts through the conditioning path alone and leaves the fixed time $\tstar$ and the input pixels untouched, and when the window covers the whole image it reduces to the rule of the backbone.
Neither part of SLR suffices alone.
With one part only, the restored region loses quality at the largest sizes, whereas with both it keeps its quality up to 4096\,px, as shown in \cref{fig:twoobs} and analyzed in \cref{sec:ablations}.\fillend

\subsection{Inter View Prediction Matching}\label{sec:ivpm}
After SLR, inference and training still differ in where a location falls in the window.
At inference, a location lies in the shifted windows of many tokens, at a different position in each.
In training, it appears once, at one position of one patch, so no loss compares the predictions of the same content at different positions.
We propose Inter View Prediction Matching (IVPM), which shows the model such shifted views in training, as shown in \cref{fig:overview}(d).\fillend

We take a training region larger than a training patch and degrade it once as a whole.
From this region we draw two overlapping small patches, which are two views of the same degraded region, and restore each in its own forward pass.
A location in their overlap $\Omega$ has the same degraded content in both views but lies at a different position within each.
We require the final outputs $\pred^{(1)}$ and $\pred^{(2)}$ of the two views, which VES forms in \cref{sec:ves}, to agree on the overlap after a low-pass filter,
\begin{equation}
  \Lcons=\frac{1}{|\Omega|}\,\big\|\,G_{\sigma_c}\pred^{(1)}-G_{\sigma_c}\pred^{(2)}\,\big\|_{1,\Omega},
  \label{eq:cons}
\end{equation}
where $G_{\sigma_c}$ denotes Gaussian low-pass filtering with standard deviation $\sigma_c$, applied to each output over its whole extent, and $\|\cdot\|_{1,\Omega}$ is the $L_1$ norm over the overlap, with both outputs read at the same locations of the training region.
The filter makes the loss constrain the overall appearance and leave the details free.
The details remain governed by the other losses of \cref{sec:train}.
IVPM acts in training alone and changes neither the network nor the inference.\fillend

\subsection{Variable Euler Step}\label{sec:ves}
According to the manifold assumption, clean images lie on a low-dimensional manifold, whereas the noise and the velocity spread over the whole pixel space.
Consistent with this assumption, JiT~\cite{jit} shows that a transformer on high-dimensional pixel patches is effective when it predicts the clean image.
Our backbone follows this $x$-prediction.
Under one-step $x$-prediction, taking $\bd$ directly as the output amounts to a full Euler step from the single time $\tstar$, applied uniformly to all frequency bands and spatial locations.
In Real-ISR, however, the prediction is not equally accurate everywhere: how much of the predicted correction $\bd-\by$ is right varies across frequency bands and image regions.
A uniform full step applies the whole predicted correction in every frequency band and region.\fillend

Variable Euler Step (VES) generalizes the uniform full step to a step size that varies across both frequency bands and spatial locations, as shown at the end of the pipeline in \cref{fig:overview}(a),
\begin{equation}
  \pred=\by+\sum_{b=0}^{B-1}\mathbf{s}_b\odot P_b(\bd-\by),\qquad \mathbf{s}_b\in[0,1]^{H\times W},
  \label{eq:step}
\end{equation}
where $P_b$ extracts the $b$-th frequency band and $\mathbf{s}_b$ is its map of normalized step sizes.
The $B$ bands are constructed from Gaussian filters and sum to the identity, so setting $\mathbf{s}_b=1$ for all $b$ recovers the prediction $\bd$.
A lightweight gate network predicts one step size per band $b$ and token cell $k$, from which the maps $\mathbf{s}_b$ are interpolated, and it is supervised by the closed-form target
\begin{equation}
  s^{\ast}_{b,k}=\clip\!\left(\frac{\langle P_b(\bx-\by),\,P_b(\bd-\by)\rangle_k}{\|P_b(\bd-\by)\|_k^2},\,0,\,1\right),
  \label{eq:proj}
\end{equation}
where $\langle\cdot,\cdot\rangle_k$ and $\|\cdot\|_k$ denote the inner product and the $L_2$ norm over the pixels of cell $k$, so that the target projects the true residual $P_b(\bx-\by)$ onto the predicted residual $P_b(\bd-\by)$.
The auxiliary loss $\Lstep$ is the squared error to this target weighted by the band energy $E_{b,k}=\|P_b(\bd-\by)\|_k^2$. It treats $\bd$ as a constant and updates the gate only.
The filter bank, the gate and the loss are detailed in \cref{supp:ves}.\fillend

\noindent\textbf{Theoretical Analysis.}
Under the linear flow-matching path $\bx_t=(1-t)\,\bx_0+t\,\boldsymbol{\epsilon}$ of JiT~\cite{jit}, a clean-image predictor $\hat{\bx}_0$ defines the velocity $(\bx_t-\hat{\bx}_0)/t$, and an Euler step of length $\Delta$ along it updates the state as
\begin{equation}
  \bx_{t-\Delta}=\bx_t+\frac{\Delta}{t}\,\big(\hat{\bx}_0-\bx_t\big).
  \label{eq:euler}
\end{equation}
With $\bx_t=\by$, $t=\tstar$ and $\hat{\bx}_0=\bd$, the full step $\Delta=\tstar$ lands on $\bd$, and \cref{eq:step} takes only the fraction $s_{b,k}=\Delta_{b,k}/\tstar$ of this step in band $b$ and cell $k$, so the step size sets where each band stops along the same move.
Intuitively, a band should take the full step where its predicted correction is accurate and a shorter one where it is not.
For a step size constant over a cell, the target of \cref{eq:proj} is the least-squares step on $[0,1]$, so its band-wise error $e_{b,k}(s)=\|s\,P_b(\bd-\by)-P_b(\bx-\by)\|_k^2$ is no larger than that of either endpoint, the input at $s=0$ and the one-step prediction at $s=1$,
\begin{equation}
  e_{b,k}(s^{\ast}_{b,k})\le\min\big(e_{b,k}(0),\,e_{b,k}(1)\big).
  \label{eq:bound}
\end{equation}
This property belongs to the target, which requires the HQ image. At inference, the gate approximates it without the HQ image. The full derivation is in \cref{supp:ves}.\fillend

\begin{table*}[t]
\centering
\caption{\textbf{Quantitative comparison on DRealSR and Syn4K-50.} The best and second-best results of each benchmark are in \textbf{bold} and \underline{underlined}. StrSR-F and StrSR-Z denote StrSR with the FLUX and Z-Image backbones, and VOSR-s1 the one-step VOSR.}
\label{tab:main}\label{tab:main_drealsr}\label{tab:main_syn4k}
\resizebox{\textwidth}{!}{%
\begin{tabular}{lcccccccccccc}
\toprule
Method & PSNR$\uparrow$ & SSIM$\uparrow$ & LPIPS$\downarrow$ & DISTS$\downarrow$ & A-FINE$\downarrow$ & MUSIQ$\uparrow$ & MANIQA$\uparrow$ & CLIPIQA+$\uparrow$ & TOPIQ-NR$\uparrow$ & LIQE$\uparrow$ & Q-Align$\uparrow$ & HyperIQA$\uparrow$ \\
\midrule
\rowcolor{gray!12}\multicolumn{13}{c}{\textbf{\textit{DRealSR}} ($\times4$, $512\times512$ outputs)} \\
ResShift~\cite{resshift} & 27.05 & 0.7404 & 0.3871 & 0.2632 & 57.58 & 51.25 & 0.4666 & 0.5052 & 0.4530 & 2.675 & 2.861 & 0.4609 \\
SeeSR~\cite{seesr2024wu} & 28.07 & 0.7684 & 0.3174 & 0.2315 & 22.78 & 65.08 & 0.6052 & 0.6793 & \underline{0.6575} & 4.127 & 3.588 & \underline{0.6641} \\
SUPIR~\cite{supir2024yu} & 26.86 & 0.6464 & 0.4593 & 0.2828 & 54.91 & 52.74 & 0.5242 & 0.5861 & 0.5067 & 2.963 & 3.189 & 0.5408 \\
SinSR~\cite{sinsr2024wang} & \underline{28.21} & 0.7546 & 0.3492 & 0.2484 & 58.53 & 57.87 & 0.5050 & 0.5678 & 0.5352 & 3.307 & 3.206 & 0.5360 \\
OSEDiff~\cite{osediff2024wu} & 27.92 & \textbf{0.7835} & 0.2967 & 0.2162 & 21.40 & 64.69 & 0.5898 & \underline{0.6822} & 0.6002 & 3.940 & 3.540 & 0.6080 \\
HYPIR~\cite{hypir2025lin} & 26.07 & 0.7285 & 0.3282 & 0.2307 & 16.14 & 61.39 & 0.6024 & 0.6457 & 0.5688 & 3.761 & 3.542 & 0.5765 \\
DiT4SR~\cite{dit4sr2025duan} & 26.44 & 0.7148 & 0.3353 & 0.2325 & 15.34 & 62.91 & 0.6060 & 0.6293 & 0.5523 & 3.785 & 3.251 & 0.5731 \\
TSD-SR~\cite{tsdsr2024dong} & 27.77 & 0.7559 & 0.2966 & \underline{0.2136} & 17.35 & \underline{66.61} & 0.5874 & 0.6756 & 0.6181 & \underline{4.129} & \underline{3.604} & 0.6123 \\
ODTSR~\cite{odtsr2025fang} & 28.16 & \underline{0.7740} & \textbf{0.2591} & \textbf{0.1926} & 20.29 & 62.86 & \underline{0.6225} & 0.6310 & 0.5597 & 3.574 & 3.462 & 0.5822 \\
StrSR-F~\cite{strsr2026wang} & 24.28 & 0.7468 & \underline{0.2815} & 0.2211 & \underline{14.17} & 61.72 & 0.5896 & 0.6370 & 0.5259 & 3.588 & 3.385 & 0.5336 \\
StrSR-Z~\cite{strsr2026wang} & 23.47 & 0.6877 & 0.3447 & 0.2454 & 19.53 & 62.68 & 0.5650 & 0.6506 & 0.6004 & 3.607 & 3.451 & 0.5827 \\
VOSR-s1~\cite{vosr2026wu} & 27.08 & 0.7152 & 0.3458 & 0.2381 & 32.72 & 66.40 & 0.6058 & 0.6227 & 0.6238 & 3.691 & 3.501 & 0.6503 \\
\midrule
\rowcolor{ours} \textbf{\ours{} (Ours)} & \textbf{28.40} & 0.7508 & 0.3398 & 0.2422 & \textbf{6.49} & \textbf{68.58} & \textbf{0.6546} & \textbf{0.7064} & \textbf{0.6619} & \textbf{4.526} & \textbf{3.770} & \textbf{0.6699} \\
\midrule
\rowcolor{gray!12}\multicolumn{13}{c}{\textbf{\textit{Syn4K-50}} ($\times4$, $4096\times4096$ outputs)} \\
ResShift~\cite{resshift} & \textbf{24.94} & 0.5804 & 0.5486 & 0.2565 & 44.69 & 34.16 & 0.4537 & 0.5062 & 0.4260 & 1.892 & 4.407 & 0.4513 \\
SeeSR~\cite{seesr2024wu} & \underline{24.84} & \textbf{0.6121} & 0.5151 & 0.2275 & 18.26 & 42.08 & 0.5536 & 0.6437 & 0.5919 & 2.967 & 4.465 & 0.5440 \\
SUPIR~\cite{supir2024yu} & 24.49 & 0.5479 & 0.4854 & 0.2391 & 46.46 & 35.42 & 0.5126 & 0.5376 & 0.4433 & 1.991 & 4.350 & 0.4615 \\
SinSR~\cite{sinsr2024wang} & \textbf{24.94} & 0.5660 & 0.5332 & 0.2191 & 54.38 & 33.47 & 0.4734 & 0.5280 & 0.4882 & 1.958 & 4.371 & 0.4806 \\
OSEDiff~\cite{osediff2024wu} & 24.44 & 0.5944 & 0.4936 & 0.2242 & 24.92 & 38.94 & 0.5474 & 0.6461 & 0.5761 & 2.874 & 4.440 & 0.5481 \\
HYPIR~\cite{hypir2025lin} & 23.10 & 0.5631 & 0.5007 & 0.2014 & 23.47 & \underline{44.32} & 0.5103 & 0.6604 & 0.5716 & 3.063 & 4.548 & 0.5284 \\
DiT4SR~\cite{dit4sr2025duan} & 22.33 & 0.5312 & 0.5568 & 0.2623 & 13.84 & 40.74 & \underline{0.5824} & 0.6480 & 0.5760 & \underline{3.494} & 4.482 & 0.5590 \\
TSD-SR~\cite{tsdsr2024dong} & 23.37 & 0.5440 & 0.4689 & 0.1949 & 29.63 & \textbf{46.74} & 0.5679 & \underline{0.6813} & \underline{0.6043} & 3.333 & 4.425 & \underline{0.5750} \\
ODTSR~\cite{odtsr2025fang} & 24.58 & 0.5826 & \underline{0.4634} & \textbf{0.1808} & 31.96 & 43.36 & 0.5280 & 0.6037 & 0.4793 & 2.510 & 4.401 & 0.4909 \\
StrSR-F~\cite{strsr2026wang} & 23.23 & \underline{0.5975} & \textbf{0.4452} & \underline{0.1887} & \underline{12.39} & 42.43 & 0.5398 & 0.6096 & 0.4658 & 2.669 & \textbf{4.720} & 0.4678 \\
StrSR-Z~\cite{strsr2026wang} & 22.50 & 0.5560 & 0.4745 & 0.2006 & 20.80 & 41.99 & 0.5425 & 0.6545 & 0.5670 & 2.912 & \underline{4.697} & 0.5239 \\
VOSR-s1~\cite{vosr2026wu} & 23.75 & 0.5665 & 0.5409 & 0.2209 & 23.63 & 34.93 & 0.4916 & 0.5927 & 0.5641 & 2.593 & 4.161 & 0.5310 \\
\midrule
\rowcolor{ours} \textbf{\ours{} (Ours)} & 24.57 & 0.5825 & 0.4928 & 0.2346 & \textbf{6.28} & 41.40 & \textbf{0.6148} & \textbf{0.7274} & \textbf{0.6344} & \textbf{3.802} & 4.523 & \textbf{0.6057} \\
\bottomrule
\end{tabular}}
\end{table*}

\subsection{Training and Inference}\label{sec:train}
We train the LoRA weights and the gate on pairs of overlapping $w\times w$-token views (\cref{sec:ivpm}) with the objective
\begin{equation}%
\begin{aligned}
  \mathcal{L}={}&\lambda_{\mathrm{low}}\Llow+\lambda_{\mathrm{per}}\Lper+\lambda_{\mathrm{adv}}\Ladv\\
  &+\lambda_{c}\Lcons+\lambda_{s}\Lstep,
\end{aligned}
  \label{eq:objective}
\end{equation}
where $\Llow$ is an $L_1$ loss between the low-pass filtered output and the low-pass filtered HQ image, $\Lper$ is a perceptual loss, $\Ladv$ is an adversarial loss, $\Lcons$ is the loss of \cref{eq:cons}, and $\Lstep$ is the auxiliary loss of the gate, with the weights of \cref{supp:tab:hparams}.
At inference, the whole image is restored in a single forward pass with sliding-window attention, and VES forms the final output.\fillend

\section{Experiments}\label{sec:experiments}

\subsection{Experimental Settings}\label{sec:setup}

\paragraph{Datasets.}
We train on HFAID~\cite{rapsr2025wang} with LQ inputs synthesized by the standard Real-ESRGAN degradation~\cite{realesrgan} at $\times4$, on patches of $512\times512$.
We evaluate on two groups of benchmarks.
The first group covers moderate resolutions, with the paired DRealSR~\cite{drealsr} and RealSR~\cite{realsr} and the real-world RealLR200~\cite{seesr2024wu}, RealLQ250~\cite{dreamclear2024ai}, and RealPhoto60~\cite{supir2024yu} without ground truth.
The second group tests restoration at 4K and beyond, with the real-world RealDeg~\cite{faithdiff2025chen} without ground truth and two paired benchmarks that we build, Syn4K-50 at $4096\times4096$ and SynMix-2K8K with longer sides from 2048 to 7680 pixels.
All benchmarks are at $\times4$ except RealPhoto60 at $\times2$. The results on RealSR, RealLR200, RealLQ250, and RealPhoto60 are in \cref{supp:results}, and the details of all benchmarks in \cref{supp:data}.\fillend
\paragraph{Implementation details.}
We apply rank-64 LoRA~\cite{lora} to the query, key, value, and output projections and the MLPs in all 42 generation layers of SenseNova-U1.5, keeping the other weights frozen.
We train for 5000 steps with a learning rate of $10^{-4}$ on two NVIDIA A100 80GB PCIe GPUs and evaluate the EMA weights.
Further details are in \cref{supp:impl}.
\paragraph{Evaluation metrics.}
We report the full-reference metrics PSNR, SSIM~\cite{ssim2004wang}, LPIPS~\cite{lpips}, DISTS~\cite{dists2020ding}, and A-FINE~\cite{afine2025chen}, and the no-reference metrics MUSIQ~\cite{musiq}, MANIQA~\cite{maniqa}, CLIPIQA+~\cite{clipiqa}, TOPIQ-NR~\cite{topiq2024chen}, LIQE~\cite{liqe2023zhang}, Q-Align~\cite{qalign2024wu}, and HyperIQA~\cite{hyperiqa2020su}.
Runtime and memory are measured with the protocol of \cref{supp:protocol}.\fillend
\paragraph{Baselines.}
We compare with the UNet-based methods ResShift~\cite{resshift}, SinSR~\cite{sinsr2024wang}, SeeSR~\cite{seesr2024wu}, SUPIR~\cite{supir2024yu}, OSEDiff~\cite{osediff2024wu}, and HYPIR~\cite{hypir2025lin}, and with the DiT-based methods DiT4SR~\cite{dit4sr2025duan}, TSD-SR~\cite{tsdsr2024dong}, ODTSR~\cite{odtsr2025fang}, StrSR~\cite{strsr2026wang}, and the one-step VOSR-s1~\cite{vosr2026wu}.
All of them use their default settings, with tiled VAE encoding and decoding on high-resolution inputs, as listed in \cref{supp:tab:methods}.\fillend

\subsection{Comparison with State-of-the-Art Methods}\label{sec:main_results}

\begin{figure*}[t]
\centering
\includegraphics[width=0.80\textwidth]{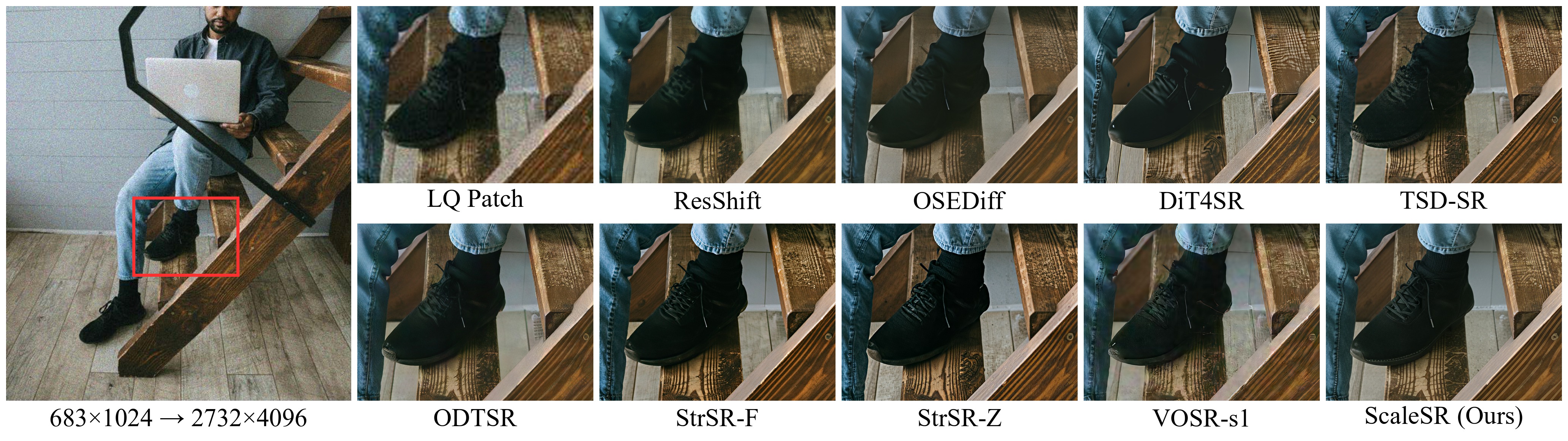}\\[2pt]
\includegraphics[width=0.80\textwidth]{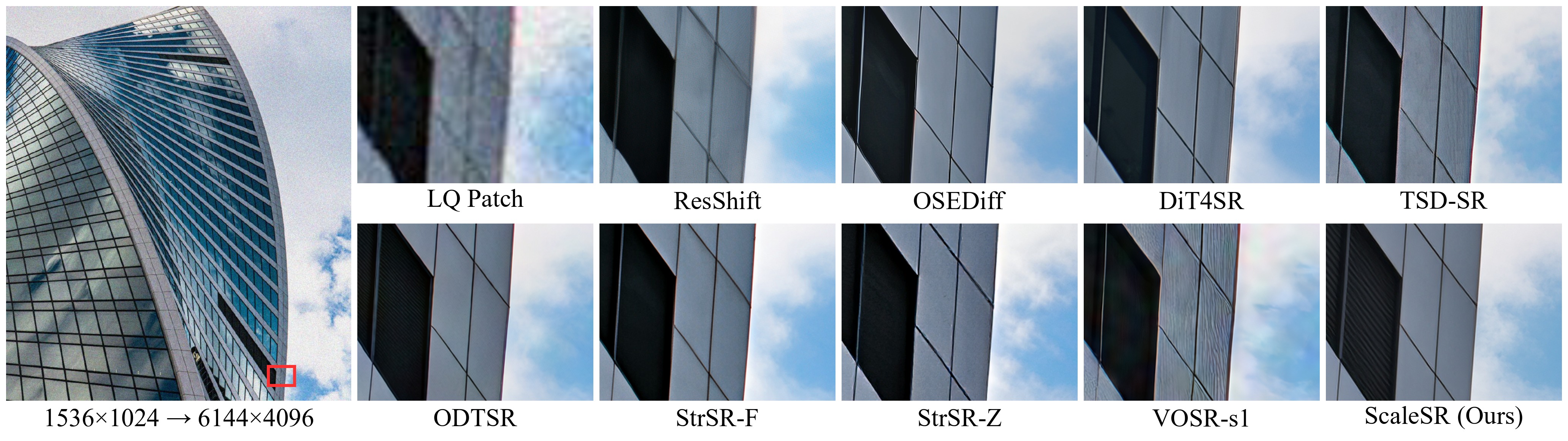}
\caption{\textbf{Qualitative comparisons} on two synthetic high-resolution images from SynMix-2K8K, with long sides of 4096 pixels (top) and 6144 pixels (bottom). Each panel shows the LQ input with the selected region marked by a red box, the LQ patch, and the patches of that region restored by representative baselines and by \ours{}. Zoom in to see the fine details.\fillend}
\label{fig:visual}
\end{figure*}
\begin{table}[t]
\centering\footnotesize
\setlength{\tabcolsep}{2pt}\renewcommand{\arraystretch}{0.92}%
\caption{\textbf{Quantitative comparison on RealDeg} ($\times4$, no ground truth). The best and second-best results of each metric are in \textbf{bold} and \underline{underlined}. \nrabbr\fillend}
\label{tab:main_realdeg}
\resizebox{\linewidth}{!}{%
\begin{tabular}{@{}lccccccc@{}}
\toprule
\nrheader
\midrule
ResShift & 32.99 & 0.4336 & 0.4949 & 0.3860 & 1.897 & 4.141 & 0.4258 \\
SeeSR & 43.39 & 0.5304 & 0.6239 & 0.5690 & 3.003 & 4.200 & 0.5394 \\
SUPIR & 29.57 & 0.4700 & 0.4267 & 0.3183 & 1.562 & 4.127 & 0.3768 \\
SinSR & 37.24 & 0.4678 & 0.5383 & 0.4811 & 2.314 & 4.155 & 0.4685 \\
OSEDiff & 44.73 & 0.5294 & 0.6511 & 0.5543 & 3.078 & \underline{4.367} & 0.5308 \\
HYPIR & 44.59 & 0.5192 & 0.6538 & 0.5490 & 3.087 & 4.360 & 0.5152 \\
DiT4SR & 43.35 & \underline{0.5619} & 0.6371 & 0.5529 & \underline{3.509} & 4.275 & 0.5464 \\
TSD-SR & \underline{46.00} & 0.5319 & \underline{0.6686} & \underline{0.5717} & 3.439 & 4.243 & 0.5457 \\
ODTSR & 42.45 & 0.5369 & 0.6159 & 0.4776 & 2.732 & 4.320 & 0.4954 \\
StrSR-F & 43.93 & 0.5224 & 0.5982 & 0.4559 & 2.772 & 4.365 & 0.4557 \\
StrSR-Z & 44.36 & 0.5150 & 0.6308 & 0.5358 & 2.947 & \textbf{4.412} & 0.4937 \\
VOSR-s1 & 40.63 & 0.5273 & 0.6198 & 0.5667 & 3.096 & 4.154 & \underline{0.5658} \\
\midrule
\rowcolor{ours} \textbf{\ours{} (Ours)} & \textbf{46.11} & \textbf{0.6085} & \textbf{0.7264} & \textbf{0.6321} & \textbf{4.031} & 4.298 & \textbf{0.5998} \\
\bottomrule
\end{tabular}}
\end{table}
\paragraph{Quantitative comparisons.}
On DRealSR (\cref{tab:main}), \ours{} achieves the best PSNR and the best scores on most perceptual metrics, including all no-reference ones.
On the high-resolution Syn4K-50 and RealDeg (\cref{tab:main,tab:main_realdeg}), it leads on most perceptual metrics.
On Syn4K-50, it also scores higher than one-step VOSR on 11 of the 12 metrics.
\ours{} thus leads in perceptual quality from 512 to 4K.
Results on the other benchmarks are in \cref{supp:results}.
\paragraph{Qualitative comparisons.}
On the high-resolution images of \cref{fig:visual}, \ours{} recovers sharper and more faithful fine details, like shoelaces, wood grain, and window louvers, and keeps flat regions, such as the sky, clean.\fillend

\begin{figure}[t]
\centering
\includegraphics[width=\linewidth]{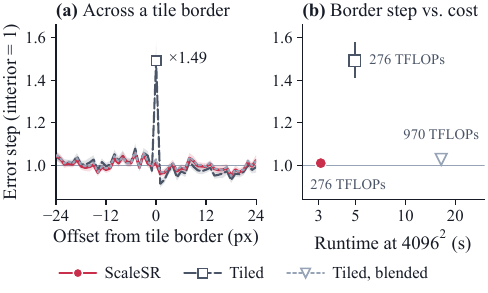}
\caption{\textbf{Tiled and whole-image inference of the same model} on Syn4K-50. (a) Horizontal axis: offset from a 512-px tile border. Vertical axis: step of the restoration error between neighboring pixels, relative to its value inside a tile, so that 1 means no seam. Non-overlapping tiles peak at the border, while \ours{} and blended tiles stay at 1. (b) Border step against runtime, labeled with FLOPs. Blending removes the seam at $3.5\times$ the FLOPs, whereas \ours{} has no seam at the FLOPs of non-overlapping tiles and the lowest runtime. Blended tiles overlap by 256\,px and are fused with Gaussian weights.\fillend}
\label{fig:tiling}
\end{figure}

\begin{figure}[t]
\centering
\includegraphics[width=\linewidth]{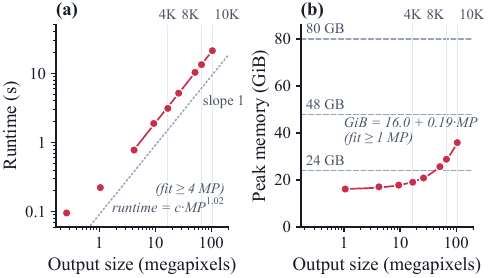}
\caption{\textbf{Efficiency of whole-image inference.} \ours{} on one A100: (a) runtime and (b) peak GPU memory against output size. Dashed lines mark 24, 48 and 80\,GB cards.\fillend}
\label{fig:efficiency}
\end{figure}

\paragraph{Cost of tiled inference.}
\Cref{fig:tiling} applies tiled inference to the same model.
Non-overlapping tiles leave a seam, with an error step at tile borders 1.49 times that inside a tile, while overlap blending removes it at $3.5\times$ the FLOPs and $5.3\times$ the runtime at $4096\times4096$.
Whole-image inference avoids both costs: it leaves no seam, and with the same FLOPs as non-overlapping tiles it runs faster, in 3.11\,s against 4.96\,s.
\paragraph{Scalability of whole-image inference.}
\ours{} scales far beyond 4K and restores a $10240\times10240$ image in 21.2\,s on one A100 (\cref{fig:efficiency}).
From $1024\times1024$ to $10240\times10240$, the pixel count grows 100 times, while runtime grows almost linearly and peak memory only from 16.2 to 35.9\,GiB.
The peaks at $4096\times4096$ and $10240\times10240$ stay below the memory of 24\,GB and 48\,GB graphics cards.\fillend

\subsection{Ablation Studies}\label{sec:ablations}

\begin{figure}[t]
\centering
\includegraphics[width=\linewidth]{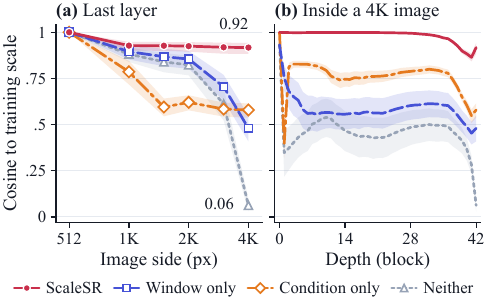}
\caption{\textbf{Feature alignment under SLR.} Vertical axis: cosine similarity between the token features of a $512\times512$ region inside a larger image and those of the same region at the training scale, 1 when they coincide. (a) Last layer, against the side of the image. (b) Inside a $4096\times4096$ image, against the depth. Only with both parts of SLR do the features stay close to the training scale. Mean over all images of Syn4K-50.\fillend}
\label{fig:slr_features}
\end{figure}

\paragraph{Effect of SLR.}
To vary the image size while keeping the content of the scored region fixed, the model restores the centered LQ crop of side $S/4$ for an image side $S$ from 512 to 4096 pixels, and only the central $512\times512$ region of the output is scored (\cref{fig:twoobs}).
The four settings combine sliding-window or full attention with the window-matched or whole-image condition, and \emph{Neither} is the backbone itself.
With both parts of SLR, the region keeps its quality up to 4096 pixels, with a change of $+0.53$\,dB in PSNR and $-0.4$ in MUSIQ from 512 pixels, whereas in the other three settings PSNR drops by 3.5 to 4.4\,dB and MUSIQ by 14 to 36 at 4096 pixels.
At the feature level (\cref{fig:slr_features}), both parts keep the region close to the training scale, with a similarity of 0.92 against 0.06 without SLR at 4096 pixels, and removing either part lowers it to 0.48 or 0.58.
The whole-image condition shifts the features already at the input of the first block, to a similarity of 0.93, and whole-image attention lowers it to 0.40 after the first block, so both parts are needed.

\paragraph{Effect of IVPM and VES.}
The full model with IVPM and VES is the best on all four metrics, raising PSNR from 24.35 to 24.57\,dB and MUSIQ from 39.95 to 41.40 over SLR alone, and removing either lowers all four (\cref{tab:ablation}).\fillend

\begin{figure}[t]
\centering
\includegraphics[width=\linewidth]{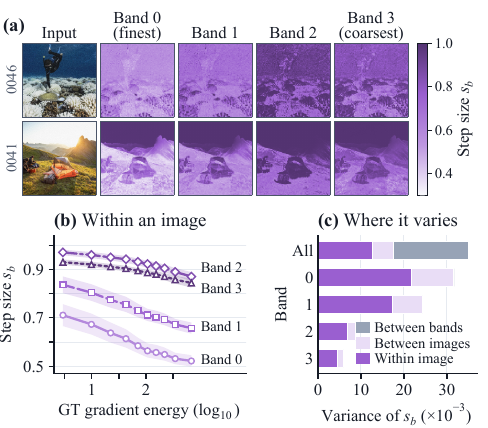}
\caption{\textbf{Step sizes learned by VES} on Syn4K-50. (a) Input and step-size maps of the four bands, from the finest (band 0) to the coarsest, for two images, darker for a step closer to 1. (b) Step size of each band against the gradient energy of the ground truth in a cell, on a log scale. (c) Variance of the step sizes, split into between-band, between-image and within-image parts. The step is shortest in the finest band and in textured regions, and it varies mostly between bands and within an image.\fillend}
\label{fig:ves_steps}
\end{figure}

\paragraph{Step sizes learned by VES.}
The learned step size is not a constant (\cref{fig:ves_steps}). Frequency bands account for 50\% of its variance and locations within an image for 36\%, while the images differ least, 14\%.
The coarse bands take steps close to 1 and keep the low-frequency structure of the prediction, while the finest band takes the smallest step, 0.59 on average against 0.93 for band 2.
Within an image, the step decreases with the gradient energy in every band, in 42 to 46 of the 50 images, small in textured regions and close to 1 in flat ones, so VES adapts it to both frequency and content.\fillend

\begin{table}[t]
\centering
\caption{\textbf{Ablation of IVPM and VES} on Syn4K-50. All variants use SLR, and each row adds the named parts to it, the last one being \ours{}. The best results are in \textbf{bold}.\fillend}
\label{tab:ablation}
\resizebox{\linewidth}{!}{%
\begin{tabular}{lcccc}
\toprule
Setting & PSNR$\uparrow$ & DISTS$\downarrow$ & MUSIQ$\uparrow$ & CLIPIQA+$\uparrow$ \\
\midrule
SLR & 24.35 & 0.2354 & 39.95 & 0.7109 \\
+ IVPM & 24.36 & 0.2351 & 40.16 & 0.7172 \\
+ VES & 24.39 & 0.2373 & 39.80 & 0.7209 \\
\rowcolor{ours} + IVPM + VES (Ours) & \textbf{24.57} & \textbf{0.2346} & \textbf{41.40} & \textbf{0.7274} \\
\bottomrule
\end{tabular}}
\end{table}

\section{Conclusion}\label{sec:conclusion}
We present \ours{}, a one-step pixel diffusion transformer that addresses the train--test scale mismatch between small-patch fine-tuning and whole-image restoration at 4K.
Scale Localized Restoration aligns computation inside the network through sliding-window attention and window-matched noise-scale conditioning, so that a whole 4K image is restored in a single forward pass with every region processed at the training scale.
Inter View Prediction Matching encourages overlapping training views to agree in their low-frequency predictions.
Variable Euler Step adapts the output step size across frequency bands and spatial locations.
Fine-tuned only on $512\times512$ patches, \ours{} achieves leading perceptual quality from $512\times512$ to 4K. It is also fast, restoring a $4096\times4096$ image $3.8\times$ faster than one-step VOSR. A single GPU suffices to restore a whole $10240\times10240$ image in one forward pass.\fillend

\clearpage

{
    \small
    \bibliographystyle{ieeenat_fullname}
    \bibliography{main}%

\begin{thebibliography}{91}
\providecommand{\natexlab}[1]{#1}
\providecommand{\url}[1]{\texttt{#1}}
\expandafter\ifx\csname urlstyle\endcsname\relax
  \providecommand{\doi}[1]{doi: #1}\else
  \providecommand{\doi}{doi: \begingroup \urlstyle{rm}\Url}\fi

\bibitem[Ai et~al.(2024)Ai, Zhou, Huang, Han, Chen, You, and
  Yang]{dreamclear2024ai}
Yuang Ai, Xiaoqiang Zhou, Huaibo Huang, Xiaotian Han, Zhengyu Chen, Quanzeng
  You, and Hongxia Yang.
\newblock {DreamClear}: High-capacity real-world image restoration with
  privacy-safe dataset curation.
\newblock In \emph{NeurIPS}, 2024.

\bibitem[Bar-Tal et~al.(2023)Bar-Tal, Yariv, Lipman, and Dekel]{multidiffusion}
Omer Bar-Tal, Lior Yariv, Yaron Lipman, and Tali Dekel.
\newblock {MultiDiffusion}: Fusing diffusion paths for controlled image
  generation.
\newblock In \emph{ICML}, 2023.

\bibitem[{Black Forest Labs}(2024)]{flux2024}
{Black Forest Labs}.
\newblock {FLUX}, 2024.

\bibitem[Cai and Garabito(2026)]{iris3b2026cai}
Hanqiu~Li Cai and Chema Garabito.
\newblock {Iris-3B}: Going beyond the latent with pixel-space diffusion
  training, conversion and fine-tuning.
\newblock \emph{arXiv preprint arXiv:2610.09450}, 2026.

\bibitem[Cai et~al.(2019)Cai, Zeng, Yong, Cao, and Zhang]{realsr}
Jianrui Cai, Hui Zeng, Hongwei Yong, Zisheng Cao, and Lei Zhang.
\newblock Toward real-world single image super-resolution: A new benchmark and
  a new model.
\newblock In \emph{ICCV}, 2019.

\bibitem[Cai et~al.(2026)Cai, Chen, Gao, et~al.]{hidreamo1}
Qi Cai, Jingwen Chen, Chengmin Gao, et~al.
\newblock {HiDream-O1-Image}: A natively unified image generative foundation
  model with pixel-level unified transformer.
\newblock \emph{arXiv preprint arXiv:2605.11061}, 2026.

\bibitem[Chen et~al.(2025{\natexlab{a}})Chen, Li, Wu, Zhang, Chen, Zhang, and
  Zhang]{adcsr2025chen}
Bin Chen, Gehui Li, Rongyuan Wu, Xindong Zhang, Jie Chen, Jian Zhang, and Lei
  Zhang.
\newblock Adversarial diffusion compression for real-world image
  super-resolution.
\newblock In \emph{CVPR}, 2025{\natexlab{a}}.

\bibitem[Chen and Mo(2022)]{pyiqa}
Chaofeng Chen and Jiadi Mo.
\newblock {IQA-PyTorch}: {PyTorch} toolbox for image quality assessment, 2022.

\bibitem[Chen et~al.(2024)Chen, Mo, Hou, Wu, Liao, Sun, Yan, and
  Lin]{topiq2024chen}
Chaofeng Chen, Jiadi Mo, Jingwen Hou, Haoning Wu, Liang Liao, Wenxiu Sun, Qiong
  Yan, and Weisi Lin.
\newblock {TOPIQ}: A top-down approach from semantics to distortions for image
  quality assessment.
\newblock \emph{TIP}, 2024.

\bibitem[Chen et~al.(2025{\natexlab{b}})Chen, Wu, Ma, and Zhang]{afine2025chen}
Du Chen, Tianhe Wu, Kede Ma, and Lei Zhang.
\newblock Toward generalized image quality assessment: Relaxing the perfect
  reference quality assumption.
\newblock In \emph{CVPR}, 2025{\natexlab{b}}.

\bibitem[Chen et~al.(2025{\natexlab{c}})Chen, Pan, and Dong]{faithdiff2025chen}
Junyang Chen, Jinshan Pan, and Jiangxin Dong.
\newblock {FaithDiff}: Unleashing diffusion priors for faithful image
  super-resolution.
\newblock In \emph{CVPR}, 2025{\natexlab{c}}.

\bibitem[Chu et~al.(2022)Chu, Chen, Chen, and Lu]{tlc2022chu}
Xiaojie Chu, Liangyu Chen, Chengpeng Chen, and Xin Lu.
\newblock Improving image restoration by revisiting global information
  aggregation.
\newblock In \emph{ECCV}, 2022.

\bibitem[Deng et~al.(2026)Deng, Yu, Chen, et~al.]{op4ksr2026deng}
Chengyan Deng, Pengbin Yu, Zhentao Chen, et~al.
\newblock {OP4KSR}: One-step patch-free {4K} super-resolution with periodic
  artifact suppression.
\newblock \emph{arXiv preprint arXiv:2605.13457}, 2026.

\bibitem[Diao et~al.(2026)Diao, Wang, Ding, et~al.]{sensenova}
Haiwen Diao, Jiahao Wang, Chenjing Ding, et~al.
\newblock {SenseNova-U1.5}: Towards native unified visual intelligence.
\newblock \emph{arXiv preprint arXiv:2609.11929}, 2026.

\bibitem[Ding et~al.(2022)Ding, Ma, Wang, and Simoncelli]{dists2020ding}
Keyan Ding, Kede Ma, Shiqi Wang, and Eero~P Simoncelli.
\newblock Image quality assessment: Unifying structure and texture similarity.
\newblock \emph{TPAMI}, 2022.

\bibitem[Dong et~al.(2025)Dong, Fan, Guo, Wang, Zhang, Chen, Luo, and
  Zou]{tsdsr2024dong}
Linwei Dong, Qingnan Fan, Yihong Guo, Zhonghao Wang, Qi Zhang, Jinwei Chen,
  Yawei Luo, and Changqing Zou.
\newblock {TSD-SR}: One-step diffusion with target score distillation for
  real-world image super-resolution.
\newblock In \emph{CVPR}, 2025.

\bibitem[Dong et~al.(2026)Dong, Dong, Chen, Zhang, and Wang]{dreamsr}
Qingji Dong, Hang Dong, Mingqin Chen, Rui Zhang, and Yitong Wang.
\newblock {DreamSR}: Towards ultra-high-resolution image super-resolution via a
  receptive-field enhanced diffusion transformer.
\newblock In \emph{CVPR}, 2026.

\bibitem[Du et~al.(2024)Du, Liu, Zhuo, Qi, Li, Ma, and Gao]{imax}
Ruoyi Du, Dongyang Liu, Le Zhuo, Qin Qi, Hongsheng Li, Zhanyu Ma, and Peng Gao.
\newblock {I-Max}: Maximize the resolution potential of pre-trained rectified
  flow transformers with projected flow.
\newblock \emph{arXiv preprint arXiv:2410.07536}, 2024.

\bibitem[Duan et~al.(2025)Duan, Zhang, Jin, et~al.]{dit4sr2025duan}
Zheng-Peng Duan, Jiawei Zhang, Xin Jin, et~al.
\newblock {DiT4SR}: Taming diffusion transformer for real-world image
  super-resolution.
\newblock In \emph{ICCV}, 2025.

\bibitem[Esser et~al.(2024)Esser, Kulal, Blattmann, et~al.]{sd32024esser}
Patrick Esser, Sumith Kulal, Andreas Blattmann, et~al.
\newblock Scaling rectified flow transformers for high-resolution image
  synthesis.
\newblock In \emph{ICML}, 2024.

\bibitem[Fang et~al.(2026)Fang, Chen, Yin, Hu, Yao, Zhang, Zhang, and
  Wang]{odtsr2025fang}
Yushun Fang, Yuxiang Chen, Shibo Yin, Qiang Hu, Jiangchao Yao, Ya Zhang,
  Xiaoyun Zhang, and Yanfeng Wang.
\newblock One-step diffusion transformer for controllable real-world image
  super-resolution.
\newblock In \emph{CVPR}, 2026.

\bibitem[Gu et~al.(2019)Gu, Lugmayr, Danelljan, Fritsche, Lamour, and
  Timofte]{div8k2019gu}
Shuhang Gu, Andreas Lugmayr, Martin Danelljan, Manuel Fritsche, Julien Lamour,
  and Radu Timofte.
\newblock {DIV8K}: {DIVerse} 8k resolution image dataset.
\newblock In \emph{ICCVW}, 2019.

\bibitem[Hassani et~al.(2023)Hassani, Walton, Li, Li, and Shi]{nat}
Ali Hassani, Steven Walton, Jiachen Li, Shen Li, and Humphrey Shi.
\newblock Neighborhood attention transformer.
\newblock In \emph{CVPR}, 2023.

\bibitem[He et~al.(2024)He, Yang, Chen, et~al.]{scalecrafter}
Yingqing He, Shaoshu Yang, Haoxin Chen, et~al.
\newblock {ScaleCrafter}: Tuning-free higher-resolution visual generation with
  diffusion models.
\newblock In \emph{ICLR}, 2024.

\bibitem[Ho et~al.(2020)Ho, Jain, and Abbeel]{ddpm2020ho}
Jonathan Ho, Ajay Jain, and Pieter Abbeel.
\newblock Denoising diffusion probabilistic models.
\newblock In \emph{NeurIPS}, 2020.

\bibitem[Hoogeboom et~al.(2023)Hoogeboom, Heek, and
  Salimans]{simplediffusion2023hoogeboom}
Emiel Hoogeboom, Jonathan Heek, and Tim Salimans.
\newblock Simple diffusion: End-to-end diffusion for high resolution images.
\newblock In \emph{ICML}, 2023.

\bibitem[Hoogeboom et~al.(2025)Hoogeboom, Mensink, Heek, Lamerigts, Gao, and
  Salimans]{sid22024hoogeboom}
Emiel Hoogeboom, Thomas Mensink, Jonathan Heek, Kay Lamerigts, Ruiqi Gao, and
  Tim Salimans.
\newblock Simpler diffusion: 1.5 {FID} on {ImageNet512} with pixel-space
  diffusion.
\newblock In \emph{CVPR}, 2025.

\bibitem[Hu et~al.(2022)Hu, Shen, Wallis, Allen-Zhu, Li, Wang, Wang, and
  Chen]{lora}
Edward~J. Hu, Yelong Shen, Phillip Wallis, Zeyuan Allen-Zhu, Yuanzhi Li, Shean
  Wang, Lu Wang, and Weizhu Chen.
\newblock {LoRA}: Low-rank adaptation of large language models.
\newblock In \emph{ICLR}, 2022.

\bibitem[Jin et~al.(2023)Jin, Shen, Li, and Xue]{variablesize}
Zhiyu Jin, Xuli Shen, Bin Li, and Xiangyang Xue.
\newblock Training-free diffusion model adaptation for variable-sized
  text-to-image synthesis.
\newblock In \emph{NeurIPS}, 2023.

\bibitem[Ke et~al.(2021)Ke, Wang, Wang, Milanfar, and Yang]{musiq}
Junjie Ke, Qifei Wang, Yilin Wang, Peyman Milanfar, and Feng Yang.
\newblock {MUSIQ}: Multi-scale image quality transformer.
\newblock In \emph{ICCV}, 2021.

\bibitem[Kim et~al.(2026{\natexlab{a}})Kim, Jang, Moon, Shin, Jeong, and
  Park]{fidesr2026kim}
Aro Kim, Myeongjin Jang, Chaewon Moon, Youngjin Shin, Jinwoo Jeong, and
  Sang-hyo Park.
\newblock {FiDeSR}: High-fidelity and detail-preserving one-step diffusion
  super-resolution.
\newblock In \emph{CVPR}, 2026{\natexlab{a}}.

\bibitem[Kim et~al.(2026{\natexlab{b}})Kim, Park, and Ye]{tiledprompts}
Bryan~Sangwoo Kim, Jonghyun Park, and Jong~Chul Ye.
\newblock Tiled prompts: Overcoming prompt misguidance in image and video
  super-resolution.
\newblock In \emph{ECCV}, 2026{\natexlab{b}}.

\bibitem[Lei et~al.(2026)Lei, Liu, Berner, Yu, Zheng, Wu, and Chu]{epg2025lei}
Jiachen Lei, Keli Liu, Julius Berner, Haiming Yu, Hongkai Zheng, Jiahong Wu,
  and Xiangxiang Chu.
\newblock There is no {VAE}: End-to-end pixel-space generative modeling via
  self-supervised pre-training.
\newblock In \emph{ICLR}, 2026.

\bibitem[Li et~al.(2025)Li, Cao, Guo, Li, and Zhang]{fluxsr2025li}
Jianze Li, Jiezhang Cao, Yong Guo, Wenbo Li, and Yulun Zhang.
\newblock One diffusion step to real-world super-resolution via flow trajectory
  distillation.
\newblock In \emph{ICML}, 2025.

\bibitem[Li and He(2026)]{jit}
Tianhong Li and Kaiming He.
\newblock Back to basics: Let denoising generative models denoise.
\newblock In \emph{CVPR}, 2026.

\bibitem[Li et~al.(2026)Li, Zhuang, Cao, et~al.]{linearsr}
Xiaohui Li, Shaobin Zhuang, Shuo Cao, et~al.
\newblock {LinearSR}: Unlocking linear attention for stable and efficient image
  super-resolution.
\newblock In \emph{ICLR}, 2026.

\bibitem[Li et~al.(2023)Li, Zhang, Liang, et~al.]{lsdir}
Yawei Li, Kai Zhang, Jingyun Liang, et~al.
\newblock {LSDIR}: A large scale dataset for image restoration.
\newblock In \emph{CVPRW}, 2023.

\bibitem[Lin et~al.(2024)Lin, He, Chen, et~al.]{diffbir2024lin}
Xinqi Lin, Jingwen He, Ziyan Chen, et~al.
\newblock {DiffBIR}: Toward blind image restoration with generative diffusion
  prior.
\newblock In \emph{ECCV}, 2024.

\bibitem[Lin et~al.(2025)Lin, Yu, Hu, You, Shi, Ren, Gu, and
  Dong]{hypir2025lin}
Xinqi Lin, Fanghua Yu, Jinfan Hu, Zhiyuan You, Wu Shi, Jimmy~S. Ren, Jinjin Gu,
  and Chao Dong.
\newblock Harnessing diffusion-yielded score priors for image restoration.
\newblock \emph{TOG}, 2025.

\bibitem[Lipman et~al.(2023)Lipman, Chen, Ben-Hamu, Nickel, and
  Le]{flowmatching2023lipman}
Yaron Lipman, Ricky T.~Q. Chen, Heli Ben-Hamu, Maximilian Nickel, and Matt Le.
\newblock Flow matching for generative modeling.
\newblock In \emph{ICLR}, 2023.

\bibitem[Liu et~al.(2025)Liu, Tan, and Wang]{clear}
Songhua Liu, Zhenxiong Tan, and Xinchao Wang.
\newblock {CLEAR}: Conv-like linearization revs pre-trained diffusion
  transformers up.
\newblock In \emph{NeurIPS}, 2025.

\bibitem[Liu et~al.(2023)Liu, Gong, and Liu]{rectifiedflow2023liu}
Xingchao Liu, Chengyue Gong, and Qiang Liu.
\newblock Flow straight and fast: Learning to generate and transfer data with
  rectified flow.
\newblock In \emph{ICLR}, 2023.

\bibitem[Liu et~al.(2026)Liu, Ye, Lin, Fang, and Zhang]{tide}
Yihua Liu, Fanjiang Ye, Bowen Lin, Rongyu Fang, and Chengming Zhang.
\newblock {TIDE}: Text-informed dynamic extrapolation with step-aware
  temperature control for diffusion transformers.
\newblock \emph{arXiv preprint arXiv:2603.08928}, 2026.

\bibitem[Peebles and Xie(2023)]{dit2023peebles}
William Peebles and Saining Xie.
\newblock Scalable diffusion models with transformers.
\newblock In \emph{ICCV}, 2023.

\bibitem[Podell et~al.(2024)Podell, English, Lacey, Blattmann, Dockhorn,
  M{\"u}ller, Penna, and Rombach]{sdxl2024podell}
Dustin Podell, Zion English, Kyle Lacey, Andreas Blattmann, Tim Dockhorn, Jonas
  M{\"u}ller, Joe Penna, and Robin Rombach.
\newblock {SDXL}: Improving latent diffusion models for high-resolution image
  synthesis.
\newblock In \emph{ICLR}, 2024.

\bibitem[Qiao et~al.(2026{\natexlab{a}})Qiao, Shi, Guo, Zhang, and
  Cao]{pixelir}
Bingtian Qiao, Yue Shi, Yong Guo, Wenjun Zhang, and Jiezhang Cao.
\newblock {PixelIR}: Fidelity--perception decoupling via pixel-space
  image--residual flow matching for efficient one-step real-world
  super-resolution.
\newblock \emph{arXiv preprint arXiv:2608.30782}, 2026{\natexlab{a}}.

\bibitem[Qiao et~al.(2026{\natexlab{b}})Qiao, Shi, Zhou, Guo, Zhai, and
  Cao]{sanasr}
Bingtian Qiao, Yue Shi, Yingjie Zhou, Yong Guo, Guangtao Zhai, and Jiezhang
  Cao.
\newblock Efficient one-step diffusion restoration model with compact token
  compression and linear attention.
\newblock In \emph{NeurIPS}, 2026{\natexlab{b}}.

\bibitem[Rombach et~al.(2022)Rombach, Blattmann, Lorenz, Esser, and
  Ommer]{ldm2022rombach}
Robin Rombach, Andreas Blattmann, Dominik Lorenz, Patrick Esser, and Bj{\"o}rn
  Ommer.
\newblock High-resolution image synthesis with latent diffusion models.
\newblock In \emph{CVPR}, 2022.

\bibitem[Sim{\'e}oni et~al.(2025)Sim{\'e}oni, Vo, Seitzer, et~al.]{dinov3}
Oriane Sim{\'e}oni, Huy~V. Vo, Maximilian Seitzer, et~al.
\newblock {DINOv3}.
\newblock \emph{arXiv preprint arXiv:2508.10104}, 2025.

\bibitem[Sohl-Dickstein et~al.(2015)Sohl-Dickstein, Weiss, Maheswaranathan, and
  Ganguli]{diffusion2015sohl}
Jascha Sohl-Dickstein, Eric Weiss, Niru Maheswaranathan, and Surya Ganguli.
\newblock Deep unsupervised learning using nonequilibrium thermodynamics.
\newblock In \emph{ICML}, 2015.

\bibitem[Song and Ermon(2019)]{score2019song}
Yang Song and Stefano Ermon.
\newblock Generative modeling by estimating gradients of the data distribution.
\newblock In \emph{NeurIPS}, 2019.

\bibitem[Su et~al.(2024)Su, Ahmed, Lu, Pan, Bo, and Liu]{rope}
Jianlin Su, Murtadha Ahmed, Yu Lu, Shengfeng Pan, Wen Bo, and Yunfeng Liu.
\newblock {RoFormer}: Enhanced transformer with rotary position embedding.
\newblock \emph{Neurocomputing}, 2024.

\bibitem[Su et~al.(2020)Su, Yan, Zhu, Zhang, Ge, Sun, and
  Zhang]{hyperiqa2020su}
Shaolin Su, Qingsen Yan, Yu Zhu, Cheng Zhang, Xin Ge, Jinqiu Sun, and Yanning
  Zhang.
\newblock Blindly assess image quality in the wild guided by a self-adaptive
  hyper network.
\newblock In \emph{CVPR}, 2020.

\bibitem[Sun et~al.(2025)Sun, Wu, Ma, Liu, Yi, and Zhang]{pisasr2025sun}
Lingchen Sun, Rongyuan Wu, Zhiyuan Ma, Shuaizheng Liu, Qiaosi Yi, and Lei
  Zhang.
\newblock Pixel-level and semantic-level adjustable super-resolution: A
  dual-{LoRA} approach.
\newblock In \emph{CVPR}, 2025.

\bibitem[Sun et~al.(2026)Sun, Wang, Que, Zhang, and Ma]{infscenesr2026sun}
Shoukun Sun, Zhe Wang, Xiang Que, Jiyin Zhang, and Xiaogang Ma.
\newblock {InfScene-SR}: Seamless super-resolution of arbitrarily large
  remote-sensing scenes via variance-preserving joint denoising.
\newblock \emph{arXiv preprint arXiv:2602.19736}, 2026.

\bibitem[Tai et~al.(2026)Tai, Xie, Zhao, Zhang, Zhang, Zhou, and
  Yang]{addsr2024xie}
Ying Tai, Rui Xie, Chen Zhao, Kai Zhang, Zhenyu Zhang, Jun Zhou, and Jian Yang.
\newblock {AddSR}: Accelerating diffusion-based blind super-resolution with
  adversarial diffusion distillation.
\newblock \emph{Pattern Recognition}, 2026.

\bibitem[Wang et~al.(2023)Wang, Chan, and Loy]{clipiqa}
Jianyi Wang, Kelvin C.~K. Chan, and Chen~Change Loy.
\newblock Exploring {CLIP} for assessing the look and feel of images.
\newblock In \emph{AAAI}, 2023.

\bibitem[Wang et~al.(2024{\natexlab{a}})Wang, Yue, Zhou, Chan, and
  Loy]{stablesr2024wang}
Jianyi Wang, Zongsheng Yue, Shangchen Zhou, Kelvin C.~K. Chan, and Chen~Change
  Loy.
\newblock Exploiting diffusion prior for real-world image super-resolution.
\newblock \emph{IJCV}, 2024{\natexlab{a}}.

\bibitem[Wang et~al.(2025)Wang, Fan, Chen, Gu, Huang, and Ren]{rapsr2025wang}
Jiangang Wang, Qingnan Fan, Jinwei Chen, Hong Gu, Feng Huang, and Wenqi Ren.
\newblock {RAP-SR}: {RestorAtion} prior enhancement in diffusion models for
  realistic image super-resolution.
\newblock In \emph{AAAI}, 2025.

\bibitem[Wang et~al.(2026{\natexlab{a}})Wang, Lin, Lin, et~al.]{seedvr2}
Jianyi Wang, Shanchuan Lin, Zhijie Lin, et~al.
\newblock {SeedVR2}: One-step video restoration via diffusion adversarial
  post-training.
\newblock In \emph{ICLR}, 2026{\natexlab{a}}.

\bibitem[Wang et~al.(2026{\natexlab{b}})Wang, Tang, Gong,
  et~al.]{strsr2026wang}
Jingkai Wang, Yixin Tang, Jue Gong, et~al.
\newblock Spectral and trajectory regularization for diffusion transformer
  super-resolution.
\newblock In \emph{ECCV}, 2026{\natexlab{b}}.

\bibitem[Wang et~al.(2026{\natexlab{c}})Wang, Gao, Zhu, Huang, and
  Wang]{pixnerd2025wang}
Shuai Wang, Ziteng Gao, Chenhui Zhu, Weilin Huang, and Limin Wang.
\newblock {PixNerd}: Pixel neural field diffusion.
\newblock In \emph{ICLR}, 2026{\natexlab{c}}.

\bibitem[Wang et~al.(2021)Wang, Xie, Dong, and Shan]{realesrgan}
Xintao Wang, Liangbin Xie, Chao Dong, and Ying Shan.
\newblock {Real-ESRGAN}: Training real-world blind super-resolution with pure
  synthetic data.
\newblock In \emph{ICCVW}, 2021.

\bibitem[Wang et~al.(2024{\natexlab{b}})Wang, Yang, Chen,
  et~al.]{sinsr2024wang}
Yufei Wang, Wenhan Yang, Xinyuan Chen, et~al.
\newblock {SinSR}: Diffusion-based image super-resolution in a single step.
\newblock In \emph{CVPR}, 2024{\natexlab{b}}.

\bibitem[Wang et~al.(2026{\natexlab{d}})Wang, Zhao, Li, and Zhang]{gendrpix}
Yan Wang, Shijie Zhao, Junlin Li, and Li Zhang.
\newblock Eliminating {VAE} for fast and high-resolution generative detail
  restoration.
\newblock In \emph{ICLR}, 2026{\natexlab{d}}.

\bibitem[Wang et~al.(2004)Wang, Bovik, Sheikh, and Simoncelli]{ssim2004wang}
Zhou Wang, Alan~C. Bovik, Hamid~R. Sheikh, and Eero~P. Simoncelli.
\newblock Image quality assessment: From error visibility to structural
  similarity.
\newblock \emph{TIP}, 2004.

\bibitem[Wang et~al.(2026{\natexlab{e}})Wang, Huang, Qiao, Li, Hu, Chen, and
  Lin]{allosr2026wang}
Zihan Wang, Xudong Huang, Junbo Qiao, Wei Li, Jie Hu, Xinghao Chen, and Shaohui
  Lin.
\newblock {AlloSR}$^2$: Rectifying one-step super-resolution to stay real via
  allomorphic generative flows.
\newblock In \emph{ECCV}, 2026{\natexlab{e}}.

\bibitem[Wei et~al.(2026)Wei, Ren, Chu, et~al.]{pixelumm2026wei}
Cong Wei, Xuanchi Ren, Bryan Chu, et~al.
\newblock {PixelUMM}: Encoder-free unified image and video understanding and
  generation.
\newblock \emph{arXiv preprint arXiv:2609.38597}, 2026.

\bibitem[Wei et~al.(2020)Wei, Xie, Lu, Zhan, Ye, Zuo, and Lin]{drealsr}
Pengxu Wei, Ziwei Xie, Hannan Lu, Zongyuan Zhan, Qixiang Ye, Wangmeng Zuo, and
  Liang Lin.
\newblock Component divide-and-conquer for real-world image super-resolution.
\newblock In \emph{ECCV}, 2020.

\bibitem[Woo et~al.(2023)Woo, Debnath, Hu, Chen, Liu, Kweon, and
  Xie]{convnextv2}
Sanghyun Woo, Shoubhik Debnath, Ronghang Hu, Xinlei Chen, Zhuang Liu, In~So
  Kweon, and Saining Xie.
\newblock {ConvNeXt V2}: Co-designing and scaling {ConvNets} with masked
  autoencoders.
\newblock In \emph{CVPR}, 2023.

\bibitem[Wu et~al.(2024{\natexlab{a}})Wu, Zhang, Zhang, et~al.]{qalign2024wu}
Haoning Wu, Zicheng Zhang, Weixia Zhang, et~al.
\newblock {Q-Align}: Teaching {LMMs} for visual scoring via discrete
  text-defined levels.
\newblock In \emph{ICML}, 2024{\natexlab{a}}.

\bibitem[Wu et~al.(2024{\natexlab{b}})Wu, Sun, Ma, and Zhang]{osediff2024wu}
Rongyuan Wu, Lingchen Sun, Zhiyuan Ma, and Lei Zhang.
\newblock One-step effective diffusion network for real-world image
  super-resolution.
\newblock In \emph{NeurIPS}, 2024{\natexlab{b}}.

\bibitem[Wu et~al.(2024{\natexlab{c}})Wu, Yang, Sun, Zhang, Li, and
  Zhang]{seesr2024wu}
Rongyuan Wu, Tao Yang, Lingchen Sun, Zhengqiang Zhang, Shuai Li, and Lei Zhang.
\newblock {SeeSR}: Towards semantics-aware real-world image super-resolution.
\newblock In \emph{CVPR}, 2024{\natexlab{c}}.

\bibitem[Wu et~al.(2026{\natexlab{a}})Wu, Sun, Zhang, Kong, Zhao, Wang, and
  Zhang]{vosr2026wu}
Rongyuan Wu, Lingchen Sun, Zhengqiang Zhang, Xiangtao Kong, Jixin Zhao, Shihao
  Wang, and Lei Zhang.
\newblock {VOSR}: A vision-only generative model for image super-resolution.
\newblock In \emph{CVPR}, 2026{\natexlab{a}}.

\bibitem[Wu et~al.(2026{\natexlab{b}})Wu, Song, Tan, He, and Liu]{freeswim}
Yunfeng Wu, Jiayi Song, Zhenxiong Tan, Zihao He, and Songhua Liu.
\newblock {FreeSwim}: Revisiting sliding-window attention mechanisms for
  training-free ultra-high-resolution video generation.
\newblock In \emph{ECCV}, 2026{\natexlab{b}}.

\bibitem[Wu et~al.(2025)Wu, Sun, Zhou, et~al.]{omgsr}
Zhiqiang Wu, Zhaomang Sun, Tong Zhou, et~al.
\newblock {OMGSR}: You only need one mid-timestep guidance for real-world image
  super-resolution.
\newblock \emph{arXiv preprint arXiv:2508.08227}, 2025.

\bibitem[Yang et~al.(2022)Yang, Wu, Shi, Lao, Gong, Cao, Wang, and
  Yang]{maniqa}
Sidi Yang, Tianhe Wu, Shuwei Shi, Shanshan Lao, Yuan Gong, Mingdeng Cao, Jiahao
  Wang, and Yujiu Yang.
\newblock {MANIQA}: Multi-dimension attention network for no-reference image
  quality assessment.
\newblock In \emph{CVPRW}, 2022.

\bibitem[Yang et~al.(2024{\natexlab{a}})Yang, Wu, Ren, Xie, and
  Zhang]{pasd2024yang}
Tao Yang, Rongyuan Wu, Peiran Ren, Xuansong Xie, and Lei Zhang.
\newblock Pixel-aware stable diffusion for realistic image super-resolution and
  personalized stylization.
\newblock In \emph{ECCV}, 2024{\natexlab{a}}.

\bibitem[Yang et~al.(2024{\natexlab{b}})Yang, Jiang, Hong, Teng, Zheng, Dong,
  Ding, and Tang]{infdit}
Zhuoyi Yang, Heyang Jiang, Wenyi Hong, Jiayan Teng, Wendi Zheng, Yuxiao Dong,
  Ming Ding, and Jie Tang.
\newblock {Inf-DiT}: Upsampling any-resolution image with memory-efficient
  diffusion transformer.
\newblock In \emph{ECCV}, 2024{\natexlab{b}}.

\bibitem[Yu et~al.(2024)Yu, Gu, Li, et~al.]{supir2024yu}
Fanghua Yu, Jinjin Gu, Zheyuan Li, et~al.
\newblock Scaling up to excellence: Practicing model scaling for
  photo-realistic image restoration in the wild.
\newblock In \emph{CVPR}, 2024.

\bibitem[Yu et~al.(2026)Yu, Xiong, Nie, Sheng, Liu, and Luo]{pixeldit2025yu}
Yongsheng Yu, Wei Xiong, Weili Nie, Yichen Sheng, Shiqiu Liu, and Jiebo Luo.
\newblock {PixelDiT}: Pixel diffusion transformers for image generation.
\newblock In \emph{CVPR}, 2026.

\bibitem[Yue et~al.(2023)Yue, Wang, and Loy]{resshift}
Zongsheng Yue, Jianyi Wang, and Chen~Change Loy.
\newblock {ResShift}: Efficient diffusion model for image super-resolution by
  residual shifting.
\newblock In \emph{NeurIPS}, 2023.

\bibitem[Zhang et~al.(2024{\natexlab{a}})Zhang, Yue, Pei, Ren, and Cao]{s3diff}
Aiping Zhang, Zongsheng Yue, Renjing Pei, Wenqi Ren, and Xiaochun Cao.
\newblock Degradation-guided one-step image super-resolution with diffusion
  priors.
\newblock \emph{arXiv preprint arXiv:2409.17058}, 2024{\natexlab{a}}.

\bibitem[Zhang et~al.(2025)Zhang, Huang, Liu, Guo, and
  Huang]{diffusion4k2025zhang}
Jinjin Zhang, Qiuyu Huang, Junjie Liu, Xiefan Guo, and Di Huang.
\newblock {Diffusion-4K}: Ultra-high-resolution image synthesis with latent
  diffusion models.
\newblock In \emph{CVPR}, 2025.

\bibitem[Zhang et~al.(2018)Zhang, Isola, Efros, Shechtman, and Wang]{lpips}
Richard Zhang, Phillip Isola, Alexei~A. Efros, Eli Shechtman, and Oliver Wang.
\newblock The unreasonable effectiveness of deep features as a perceptual
  metric.
\newblock In \emph{CVPR}, 2018.

\bibitem[Zhang et~al.(2024{\natexlab{b}})Zhang, Chen, Zhao, Chen, Tang, and
  Liang]{hidiffusion}
Shen Zhang, Zhaowei Chen, Zhenyu Zhao, Yuhao Chen, Yao Tang, and Jiajun Liang.
\newblock {HiDiffusion}: Unlocking higher-resolution creativity and efficiency
  in pretrained diffusion models.
\newblock In \emph{ECCV}, 2024{\natexlab{b}}.

\bibitem[Zhang et~al.(2026)Zhang, Duan, Guo, Jiang, Li, Cheng, and
  Li]{tadsr2026zhang}
Tianyi Zhang, Zheng-Peng Duan, Chun-Le Guo, Peng-Tao Jiang, Bo Li, Ming-Ming
  Cheng, and Chongyi Li.
\newblock Time-aware one step diffusion network for real-world image
  super-resolution.
\newblock In \emph{CVPR}, 2026.

\bibitem[Zhang et~al.(2023)Zhang, Zhai, Wei, Yang, and Ma]{liqe2023zhang}
Weixia Zhang, Guangtao Zhai, Ying Wei, Xiaokang Yang, and Kede Ma.
\newblock Blind image quality assessment via vision-language correspondence: A
  multitask learning perspective.
\newblock In \emph{CVPR}, 2023.

\bibitem[Zhao et~al.(2025)Zhao, Yan, Yang, Zhu, Zhang, Liu, Li, and
  Zhu]{ultraimage}
Min Zhao, Bokai Yan, Xue Yang, Hongzhou Zhu, Jintao Zhang, Shilong Liu,
  Chongxuan Li, and Jun Zhu.
\newblock {UltraImage}: Rethinking resolution extrapolation in image diffusion
  transformers.
\newblock \emph{arXiv preprint arXiv:2512.04504}, 2025.

\bibitem[Zhu et~al.(2026)Zhu, Huang, Xu, et~al.]{fourklsdb2026zhu}
Zihao Zhu, Kuan-Ru Huang, Zhaoming Xu, et~al.
\newblock {4KLSDB}: A large-scale dataset for {4K} image restoration and
  generation.
\newblock In \emph{CVPRW}, 2026.

\bibitem[Zuo et~al.(2025)Zuo, Zheng, Wu, et~al.]{fourkagent}
Yushen Zuo, Qi Zheng, Mingyang Wu, et~al.
\newblock {4KAgent}: Agentic any image to {4K} super-resolution.
\newblock In \emph{NeurIPS}, 2025.

\end{thebibliography}
}

\twocolumn[\centering\Large\textbf{Supplementary Material}\\\vspace{1.0em}]
\microtypesetup{protrusion=true,expansion=true}%
\appendix
\setcounter{figure}{0}\setcounter{table}{0}\setcounter{equation}{0}\setcounter{algorithm}{0}
\renewcommand{\thefigure}{S\arabic{figure}}\renewcommand{\theHfigure}{S\arabic{figure}}
\renewcommand{\thetable}{S\arabic{table}}\renewcommand{\theHtable}{S\arabic{table}}
\renewcommand{\theequation}{S\arabic{equation}}\renewcommand{\theHequation}{S\arabic{equation}}
\renewcommand{\thealgorithm}{S\arabic{algorithm}}\def\theHalgorithm{S\arabic{algorithm}}
\makeatletter\def\theHALG@line{\thealgorithm.\arabic{ALG@line}}\makeatother
\crefname{appendix}{Sec.}{Secs.}\Crefname{appendix}{Sec.}{Secs.}
\crefname{subappendix}{Sec.}{Secs.}\Crefname{subappendix}{Sec.}{Secs.}
\crefname{algorithm}{Alg.}{Algs.}\Crefname{algorithm}{Alg.}{Algs.}

\newcolumntype{C}{>{\centering\arraybackslash}X}
\newcolumntype{L}{>{\raggedright\arraybackslash}X}
\makeatletter
\setlength{\@fptop}{0pt}\setlength{\@dblfptop}{0pt}
\newcommand{\suppfigtype}{\def\@captype{figure}}
\newcommand{\supptabletype}{\def\@captype{table}}
\makeatother

This supplementary material is organized as follows.
\begin{itemize}
  \setlength{\itemsep}{1pt}
  \item \textbf{\ref{supp:results}\hspace{1em}\nameref{supp:results}.} Comparisons on five test sets not reported in the main paper, visual comparisons, the user study, and the runtime, steps and tiling of all methods.
  \item \textbf{\ref{supp:ves}\hspace{1em}\nameref{supp:ves}.} The filter bank, the gate and the loss, the steps that \cref{sec:ves} skips, a comparison with constant step sizes, and the learned step sizes.\fillend
  \item \textbf{\ref{supp:slr}\hspace{1em}\nameref{supp:slr}.} The values of the noise-scale condition, the implementation of sliding-window attention, and the region probe of \cref{fig:twoobs,fig:slr_features}.\fillend
  \item \textbf{\ref{supp:ivpm}\hspace{1em}\nameref{supp:ivpm}.} How the two views are drawn and how the loss is computed.\fillend
  \item \textbf{\ref{supp:vae}\hspace{1em}\nameref{supp:vae}.} The peak VAE memory of the compared methods on a whole 4K image.\fillend
  \item \textbf{\ref{supp:impl}\hspace{1em}\nameref{supp:impl}.} The backbone, the notation and procedures, the hyperparameters and the losses.\fillend
  \item \textbf{\ref{supp:data}\hspace{1em}\nameref{supp:data}.} The training set, the public test sets, and the two high-resolution benchmarks built in this work.
  \item \textbf{\ref{supp:protocol}\hspace{1em}\nameref{supp:protocol}.} Metrics, runtime and memory.
  \item \textbf{\ref{supp:related}\hspace{1em}\nameref{supp:related}.} How \ours{} differs from related methods in restoring the whole image and in keeping the model at its training scale.\fillend
  \item \textbf{\ref{supp:limitations}\hspace{1em}\nameref{supp:limitations}.} Open challenges of high-resolution restoration and directions for future work.
\end{itemize}

\section{Additional Results}\label{supp:results}
\subsection{Quantitative Results}\label{supp:quant}

\ours{} is compared with all twelve baselines of \cref{sec:setup} on the eight test sets of \cref{supp:data}.
\Cref{tab:main,tab:main_realdeg} of the main paper report DRealSR, Syn4K-50 and RealDeg, and \cref{supp:tab:reallq250,supp:tab:reallr200,supp:tab:realphoto60,supp:tab:fr} report the other five sets.
The four sets with ground truth are scored with all twelve metrics, the other four with the seven no-reference metrics.
The comparisons follow the pattern of the main paper: on every set, \ours{} leads on most perceptual quality metrics.
SynMix-2K8K shows that this holds beyond 4K and for mixed sizes and aspect ratios.

\subsection{Qualitative Results}\label{supp:visual}

\newcommand{\suppvisual}[2]{%
  #1\par\vspace{2pt}{\footnotesize #2}\par\vspace{10pt}}

\Cref{supp:fig:visual1,supp:fig:visual2} compare \ours{} with representative baselines on six further high-resolution images from SynMix-2K8K, Syn4K-50 and the real-world RealDeg.\fillend

\subsection{User Study}\label{supp:userstudy}

We conduct a user study with 30 participants on 100 images from RealDeg, Syn4K-50 and SynMix-2K8K, 50 of which have ground truth.
\ours{} is compared with VOSR-s1, StrSR-Z, StrSR-F and SinSR on two criteria: the restoration quality, and the consistency with the ground truth on the images that have it.
For each image and criterion, the participants choose the best of the five results, which are shown anonymously and in random order, and \cref{supp:fig:userstudy} reports the share of votes of each method.
\ours{} receives 59\% of the votes for restoration quality, more than the other four methods together, and 38\% of the votes for consistency with the ground truth, which is the most of all five methods.\fillend

\par\smallskip\noindent
\begin{minipage}{\linewidth}
  \centering\suppfigtype
  \includegraphics[width=\linewidth]{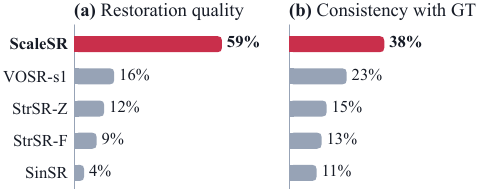}
  \caption{\textbf{User study.} Share of votes of each method (\%), from 30 participants, for each of the two evaluation criteria.\fillend}
  \label{supp:fig:userstudy}
\end{minipage}

\subsection{Runtime}\label{supp:runtime}

\Cref{supp:tab:runtime} lists the runtime of all methods: \ours{} is the fastest at both sizes, although its 8.2B generator is larger than that of every baseline except ODTSR.\fillend

\par\medskip\noindent
\begin{minipage}{\linewidth}
  \centering\supptabletype\footnotesize\setlength{\tabcolsep}{4pt}%
  \caption{\textbf{Runtime and parameters.} Seconds per image on one A100 80GB. All methods run in half precision (FP16 or BF16), and VOSR-s1 also in FP32, its default. Parameters in billions: the generator plus the auxiliary modules (VAE, text and image encoders, captioners). The best and second-best runtimes are in \textbf{bold} and \underline{underlined}.\fillend}
  \label{supp:tab:runtime}
  \begin{tabularx}{\linewidth}{@{}lrCC@{}}
    \toprule
    Method & Params (B) & $512\times512$ & $4096\times4096$ \\
    \midrule
    ResShift & 0.12 + 0.06 & 0.280 & 101 \\
    SeeSR & 1.62 + 0.63 & 4.37 & 368 \\
    SUPIR & 3.87 + 14.29 & 22.0 & 533 \\
    SinSR & 0.12 + 0.06 & 0.133 & 89.4 \\
    OSEDiff & 0.87 + 0.63 & 0.161 & 98.6 \\
    HYPIR & 1.13 + 0.42 & \underline{0.131} & 23.8 \\
    DiT4SR & 2.72 + 19.02 & 12.4 & 1120 \\
    TSD-SR & 2.12 + 0.09 & 0.160 & 100 \\
    ODTSR & 21.61 + 8.47 & 0.597 & 67.5 \\
    StrSR-F & 4.17 + 4.56 & 0.248 & 14.5 \\
    StrSR-Z & 6.79 + 4.53 & 0.307 & 21.9 \\
    VOSR-s1 (FP16) & 1.40 + 0.35 & 0.146 & \underline{11.7} \\
    VOSR-s1 (FP32) & 1.40 + 0.35 & 0.352 & 28.1 \\
    \midrule
    \rowcolor{ours} \textbf{\ours{} (Ours)} & 8.17 + 0 & \textbf{0.096} & \textbf{3.11} \\
    \bottomrule
  \end{tabularx}
\end{minipage}

\par\vfill\noindent
\begin{minipage}{\linewidth}
  \centering\supptabletype\footnotesize
  \setlength{\tabcolsep}{2pt}\renewcommand{\arraystretch}{0.92}%
  \caption{\textbf{RealLQ250} ($\times4$, no ground truth). The best and second-best results are in \textbf{bold} and \underline{underlined}. \nrabbr}
  \label{supp:tab:reallq250}
  \resizebox{\linewidth}{!}{%
\begin{tabular}{@{}lccccccc@{}}
\toprule
\nrheader%
\midrule
ResShift & 59.51 & 0.5005 & 0.5532 & 0.4693 & 2.767 & 3.632 & 0.4805 \\
SeeSR & 70.38 & 0.5927 & 0.7033 & \underline{0.6635} & 3.979 & 4.143 & \underline{0.6442} \\
SUPIR & 62.34 & 0.5792 & 0.6170 & 0.5106 & 3.272 & 4.095 & 0.5251 \\
SinSR & 65.30 & 0.5261 & 0.6041 & 0.5780 & 3.354 & 3.754 & 0.5615 \\
OSEDiff & 69.55 & 0.5782 & 0.6981 & 0.6072 & 3.904 & 4.249 & 0.6002 \\
HYPIR & 69.75 & 0.6075 & \underline{0.7195} & 0.6351 & 4.069 & 4.227 & 0.6161 \\
DiT4SR & 71.16 & \underline{0.6161} & 0.6909 & 0.6228 & 4.225 & 4.121 & 0.6189 \\
TSD-SR & \underline{73.22} & 0.5924 & 0.7131 & 0.6463 & \underline{4.319} & 4.177 & 0.6257 \\
ODTSR & 69.63 & \underline{0.6161} & 0.6624 & 0.5676 & 3.811 & 4.220 & 0.5898 \\
StrSR-F & 69.89 & 0.6154 & 0.6964 & 0.5811 & 4.014 & \textbf{4.287} & 0.5827 \\
StrSR-Z & 69.32 & 0.5775 & 0.6920 & 0.6332 & 3.804 & \underline{4.279} & 0.5937 \\
VOSR-s1 & 71.91 & 0.5971 & 0.6497 & 0.6237 & 3.903 & 3.947 & 0.6369 \\
\midrule
\rowcolor{ours} \textbf{\ours{} (Ours)} & \textbf{73.67} & \textbf{0.6590} & \textbf{0.7556} & \textbf{0.6838} & \textbf{4.661} & 4.263 & \textbf{0.6689} \\
\bottomrule
\end{tabular}}

\end{minipage}

\twocolumn[{%
  \vbox to \dimexpr\textheight-3\baselineskip\relax{%
  \vfill
  \centering\supptabletype
  \begin{minipage}[t]{\dimexpr(\textwidth-\columnsep)/2\relax}
    \centering\footnotesize\setlength{\tabcolsep}{2pt}\renewcommand{\arraystretch}{0.92}%
    \caption{\textbf{RealLR200} ($\times4$, no ground truth). The best and second-best results are in \textbf{bold} and \underline{underlined}. \nrabbr}
    \label{supp:tab:reallr200}
    \resizebox{\linewidth}{!}{%
\begin{tabular}{@{}lccccccc@{}}
\toprule
\nrheader%
\midrule
ResShift & 59.86 & 0.5260 & 0.5773 & 0.4971 & 3.054 & 3.798 & 0.5146 \\
SeeSR & 69.60 & 0.6124 & 0.7069 & \underline{0.6630} & 4.039 & 4.237 & \underline{0.6562} \\
SUPIR & 61.31 & 0.5880 & 0.6306 & 0.5331 & 3.346 & 4.109 & 0.5496 \\
SinSR & 65.09 & 0.5505 & 0.6246 & 0.5990 & 3.598 & 3.939 & 0.5923 \\
OSEDiff & 69.42 & 0.6053 & 0.7054 & 0.6048 & 4.052 & 4.259 & 0.6110 \\
HYPIR & 69.36 & 0.6387 & \underline{0.7309} & 0.6529 & 4.142 & 4.271 & 0.6439 \\
DiT4SR & 70.20 & 0.6323 & 0.6985 & 0.6300 & 4.226 & 4.123 & 0.6316 \\
TSD-SR & \underline{72.06} & 0.6151 & 0.7172 & 0.6572 & \underline{4.284} & 4.230 & 0.6440 \\
ODTSR & 69.96 & \underline{0.6482} & 0.6880 & 0.6059 & 4.043 & \textbf{4.299} & 0.6254 \\
StrSR-F & 68.86 & 0.6324 & 0.7003 & 0.5970 & 4.010 & 4.264 & 0.6020 \\
StrSR-Z & 68.77 & 0.5901 & 0.7044 & 0.6446 & 3.827 & 4.249 & 0.6117 \\
VOSR-s1 & 70.95 & 0.6228 & 0.6528 & 0.6339 & 3.958 & 4.084 & 0.6537 \\
\midrule
\rowcolor{ours} \textbf{\ours{} (Ours)} & \textbf{72.80} & \textbf{0.6681} & \textbf{0.7576} & \textbf{0.6838} & \textbf{4.595} & \underline{4.281} & \textbf{0.6772} \\
\bottomrule
\end{tabular}}

  \end{minipage}\hfill
  \begin{minipage}[t]{\dimexpr(\textwidth-\columnsep)/2\relax}
    \centering\footnotesize\setlength{\tabcolsep}{2pt}\renewcommand{\arraystretch}{0.92}%
    \caption{\textbf{RealPhoto60} ($\times2$, no ground truth). The best and second-best results are in \textbf{bold} and \underline{underlined}. \nrabbr}
    \label{supp:tab:realphoto60}
    \resizebox{\linewidth}{!}{%
\begin{tabular}{@{}lccccccc@{}}
\toprule
\nrheader%
\midrule
ResShift & 58.31 & 0.4707 & 0.5493 & 0.4970 & 2.655 & 3.073 & 0.4953 \\
SeeSR & 71.75 & 0.6077 & 0.7271 & \underline{0.6823} & 4.123 & 4.320 & \underline{0.6471} \\
SUPIR & 68.71 & 0.6104 & 0.6808 & 0.5854 & 3.937 & \underline{4.488} & 0.5910 \\
SinSR & 62.82 & 0.4573 & 0.6026 & 0.5895 & 3.018 & 3.405 & 0.5663 \\
OSEDiff & 70.46 & 0.5891 & 0.7167 & 0.6341 & 4.050 & 4.437 & 0.6180 \\
HYPIR & 71.38 & 0.6112 & \underline{0.7442} & 0.6670 & 4.313 & 4.392 & 0.6395 \\
DiT4SR & 73.05 & \underline{0.6243} & 0.7061 & 0.6460 & 4.482 & 4.210 & 0.6395 \\
TSD-SR & \textbf{74.91} & 0.6101 & 0.7356 & 0.6718 & \underline{4.555} & 4.413 & 0.6428 \\
ODTSR & 70.31 & 0.6193 & 0.6814 & 0.5702 & 3.998 & 4.333 & 0.5956 \\
StrSR-F & 71.40 & 0.6215 & 0.7204 & 0.5968 & 4.279 & \textbf{4.527} & 0.5949 \\
StrSR-Z & 71.00 & 0.5957 & 0.7217 & 0.6680 & 4.156 & 4.477 & 0.6223 \\
VOSR-s1 & 74.05 & 0.6127 & 0.6824 & 0.6382 & 4.192 & 4.135 & \underline{0.6471} \\
\midrule
\rowcolor{ours} \textbf{\ours{} (Ours)} & \underline{74.64} & \textbf{0.6620} & \textbf{0.7678} & \textbf{0.6960} & \textbf{4.772} & 4.342 & \textbf{0.6741} \\
\bottomrule
\end{tabular}}

  \end{minipage}
  \par\vspace{24pt}
  {\footnotesize\setlength{\tabcolsep}{3pt}%
   \caption{\textbf{Quantitative comparison on RealSR and SynMix-2K8K.} The best and second-best results of each set are in \textbf{bold} and \underline{underlined}.}
   \label{supp:tab:fr}
   \resizebox{\linewidth}{!}{%
\begin{tabular}{@{}lcccccccccccc@{}}
\toprule
Method & PSNR$\uparrow$ & SSIM$\uparrow$ & LPIPS$\downarrow$ & DISTS$\downarrow$ & A-FINE$\downarrow$ & MUSIQ$\uparrow$ & MANIQA$\uparrow$ & CLIPIQA+$\uparrow$ & TOPIQ-NR$\uparrow$ & LIQE$\uparrow$ & Q-Align$\uparrow$ & HyperIQA$\uparrow$ \\
\midrule
\rowcolor{gray!12}\multicolumn{13}{c}{\textbf{\textit{RealSR}} ($\times4$)} \\
ResShift~\cite{resshift} & \underline{25.66} & 0.7360 & 0.3279 & 0.2475 & 52.72 & 56.90 & 0.5108 & 0.5181 & 0.4525 & 2.854 & 3.026 & 0.4604 \\
SeeSR~\cite{seesr2024wu} & 25.15 & 0.7210 & 0.3007 & 0.2224 & 24.06 & 69.81 & 0.6451 & 0.6911 & \textbf{0.6891} & 4.136 & 3.721 & 0.6748 \\
SUPIR~\cite{supir2024yu} & 25.12 & 0.6523 & 0.3974 & 0.2560 & 50.14 & 58.82 & 0.5756 & 0.6144 & 0.5396 & 3.219 & 3.399 & 0.5449 \\
SinSR~\cite{sinsr2024wang} & \textbf{26.16} & \textbf{0.7373} & 0.3070 & 0.2339 & 58.74 & 61.09 & 0.5423 & 0.5495 & 0.5334 & 3.194 & 3.189 & 0.5297 \\
OSEDiff~\cite{osediff2024wu} & 25.15 & 0.7341 & 0.2920 & 0.2128 & 20.94 & 69.10 & 0.6335 & 0.6966 & 0.6253 & 4.068 & 3.695 & 0.6260 \\
HYPIR~\cite{hypir2025lin} & 22.90 & 0.6859 & 0.3049 & 0.2271 & 11.25 & 66.21 & 0.6511 & 0.6805 & 0.5974 & 3.964 & 3.657 & 0.5993 \\
DiT4SR~\cite{dit4sr2025duan} & 23.65 & 0.6818 & 0.3101 & 0.2232 & 16.34 & 66.79 & 0.6453 & 0.6473 & 0.5882 & 3.869 & 3.278 & 0.6008 \\
TSD-SR~\cite{tsdsr2024dong} & 24.81 & 0.7172 & 0.2743 & \underline{0.2105} & 18.05 & \underline{71.18} & 0.6347 & 0.6883 & 0.6580 & \underline{4.267} & 3.715 & 0.6435 \\
ODTSR~\cite{odtsr2025fang} & 25.07 & \underline{0.7361} & \textbf{0.2395} & \textbf{0.1893} & 15.19 & 68.25 & \underline{0.6622} & 0.6520 & 0.5939 & 3.931 & 3.607 & 0.6140 \\
StrSR-F~\cite{strsr2026wang} & 21.93 & 0.7123 & \underline{0.2642} & 0.2174 & \underline{9.80} & 67.66 & 0.6383 & 0.6684 & 0.5873 & 3.925 & 3.613 & 0.5864 \\
StrSR-Z~\cite{strsr2026wang} & 21.12 & 0.6425 & 0.3248 & 0.2461 & 24.95 & 67.11 & 0.6027 & \underline{0.6981} & 0.6561 & 3.814 & \underline{3.759} & 0.6238 \\
VOSR-s1~\cite{vosr2026wu} & 24.55 & 0.7023 & 0.2869 & 0.2127 & 23.07 & 71.06 & 0.6524 & 0.6332 & 0.6547 & 4.033 & 3.581 & \underline{0.6782} \\
\midrule
\rowcolor{ours} \textbf{\ours{} (Ours)} & 25.50 & 0.7011 & 0.3174 & 0.2309 & \textbf{4.80} & \textbf{71.32} & \textbf{0.6854} & \textbf{0.7224} & \underline{0.6784} & \textbf{4.578} & \textbf{3.851} & \textbf{0.6787} \\
\midrule
\rowcolor{gray!12}\multicolumn{13}{c}{\textbf{\textit{SynMix-2K8K}} ($\times4$, longer side 2048--7680 px)} \\
ResShift~\cite{resshift} & \textbf{25.52} & 0.6398 & 0.4065 & 0.2157 & 44.11 & 36.22 & 0.4612 & 0.5393 & 0.4310 & 2.296 & 4.314 & 0.4597 \\
SeeSR~\cite{seesr2024wu} & 25.22 & \underline{0.6428} & 0.4126 & 0.1913 & 29.42 & 50.49 & 0.5746 & 0.6726 & \underline{0.6315} & 3.637 & 4.454 & \underline{0.5914} \\
SUPIR~\cite{supir2024yu} & \underline{25.41} & 0.6060 & \underline{0.3672} & 0.1928 & 48.85 & 41.52 & 0.5294 & 0.5500 & 0.4497 & 2.529 & 4.384 & 0.4799 \\
SinSR~\cite{sinsr2024wang} & 25.24 & 0.5967 & 0.4371 & 0.2016 & 56.87 & 41.33 & 0.4818 & 0.5695 & 0.5253 & 2.668 & 4.370 & 0.5160 \\
OSEDiff~\cite{osediff2024wu} & 24.91 & \textbf{0.6438} & 0.3865 & 0.1882 & 31.14 & 49.07 & 0.5531 & 0.6604 & 0.5903 & 3.345 & 4.482 & 0.5654 \\
HYPIR~\cite{hypir2025lin} & 23.36 & 0.6030 & 0.3859 & 0.1621 & 34.26 & 48.10 & 0.5297 & 0.6705 & 0.5975 & 3.446 & 4.466 & 0.5545 \\
DiT4SR~\cite{dit4sr2025duan} & 22.90 & 0.5902 & 0.4232 & 0.1990 & \underline{24.55} & 49.27 & \underline{0.5896} & 0.6522 & 0.5810 & \underline{3.940} & 4.459 & 0.5802 \\
TSD-SR~\cite{tsdsr2024dong} & 24.03 & 0.5943 & 0.3810 & 0.1700 & 36.60 & \textbf{52.06} & 0.5649 & \underline{0.6908} & 0.6186 & 3.835 & 4.381 & 0.5911 \\
ODTSR~\cite{odtsr2025fang} & 25.16 & 0.6253 & 0.3868 & \underline{0.1538} & 34.37 & 49.71 & 0.5504 & 0.6359 & 0.5288 & 3.228 & 4.372 & 0.5351 \\
StrSR-F~\cite{strsr2026wang} & 23.58 & 0.6405 & \textbf{0.3370} & \textbf{0.1484} & 26.36 & 47.73 & 0.5624 & 0.6349 & 0.5050 & 3.347 & \textbf{4.603} & 0.5135 \\
StrSR-Z~\cite{strsr2026wang} & 22.82 & 0.6030 & 0.3701 & 0.1669 & 31.56 & 48.04 & 0.5542 & 0.6673 & 0.5995 & 3.509 & \underline{4.598} & 0.5509 \\
VOSR-s1~\cite{vosr2026wu} & 24.39 & 0.6095 & 0.4654 & 0.1925 & 35.44 & 48.11 & 0.5105 & 0.6138 & 0.5988 & 3.234 & 4.116 & 0.5627 \\
\midrule
\rowcolor{ours} \textbf{\ours{} (Ours)} & 25.08 & 0.6194 & 0.4011 & 0.1946 & \textbf{16.01} & \underline{51.89} & \textbf{0.6237} & \textbf{0.7318} & \textbf{0.6629} & \textbf{4.345} & 4.483 & \textbf{0.6292} \\
\bottomrule
\end{tabular}}
\par}
  \vfill}%
}]\null

\twocolumn[{%
  \centering\suppfigtype
  \suppvisual{\includegraphics[width=\linewidth]{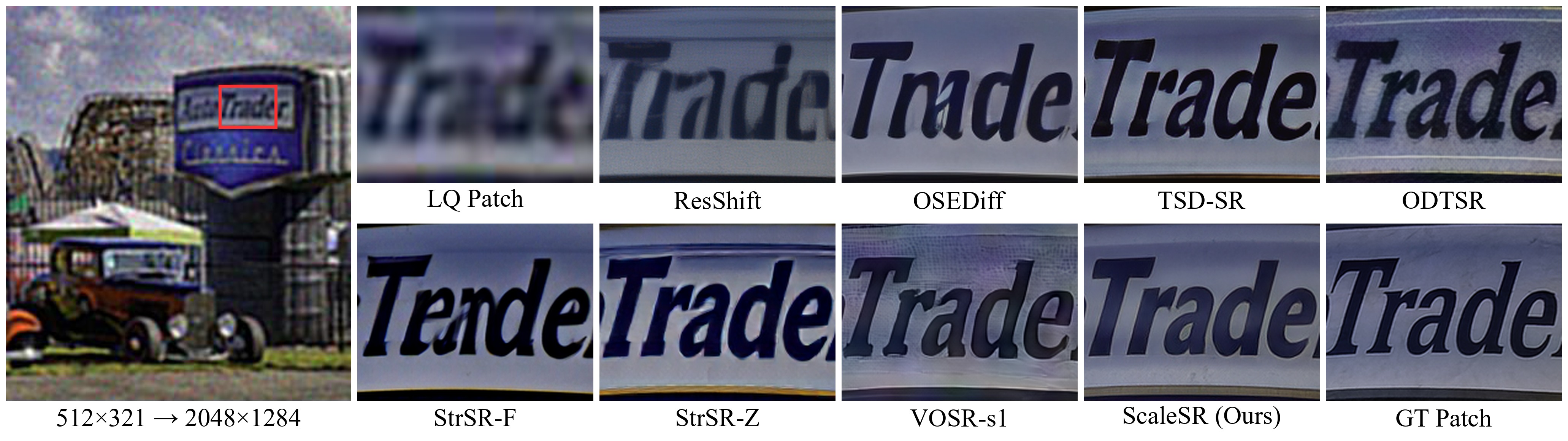}}{(a) SynMix-2K8K, LSDIR 0000201, longer side 2048 px}
  \suppvisual{\includegraphics[width=\linewidth]{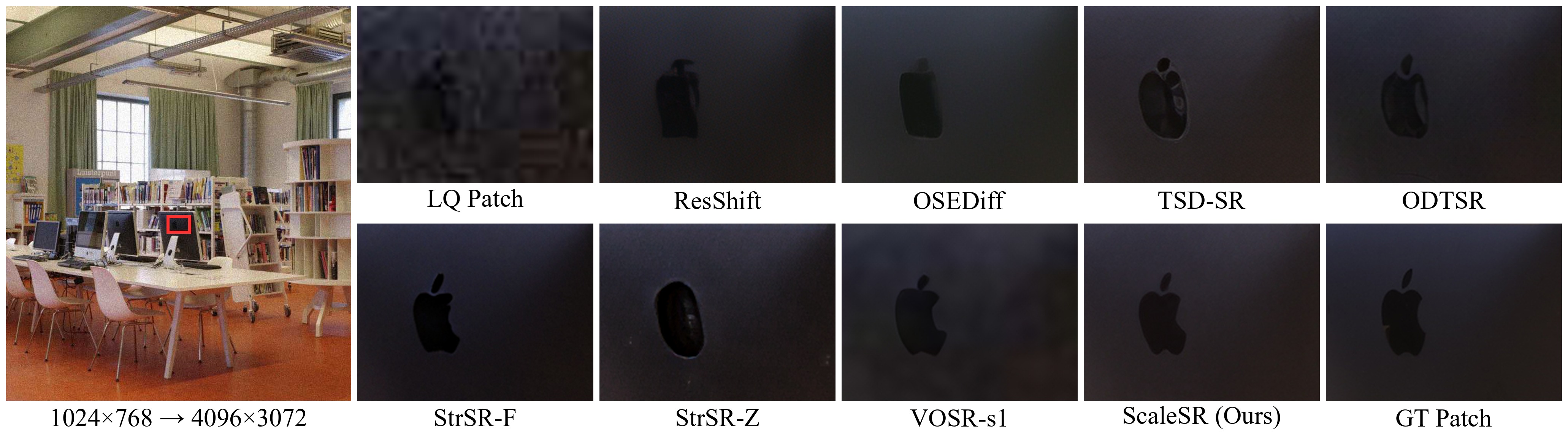}}{(b) SynMix-2K8K, DIV8K 1496, longer side 4096 px}
  \suppvisual{\includegraphics[width=\linewidth]{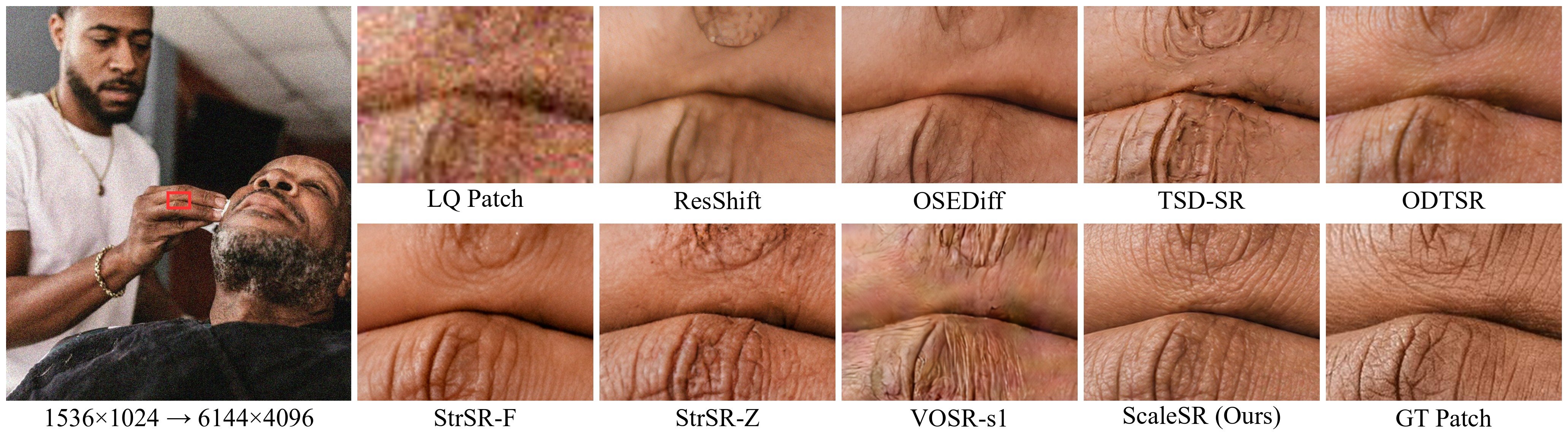}}{(c) SynMix-2K8K, 4KLSDB 147105, longer side 6144 px}
  \vspace{-6pt}
  \caption{\textbf{Qualitative comparisons at high resolution.} Each panel shows the LQ input with the selected region, the LQ patch, the patches of that region restored by each method and the ground-truth patch. Zoom in to see the fine details.\fillend}
  \label{supp:fig:visual1}
}]\null
\twocolumn[{%
  \centering\suppfigtype
  \suppvisual{\includegraphics[width=\linewidth]{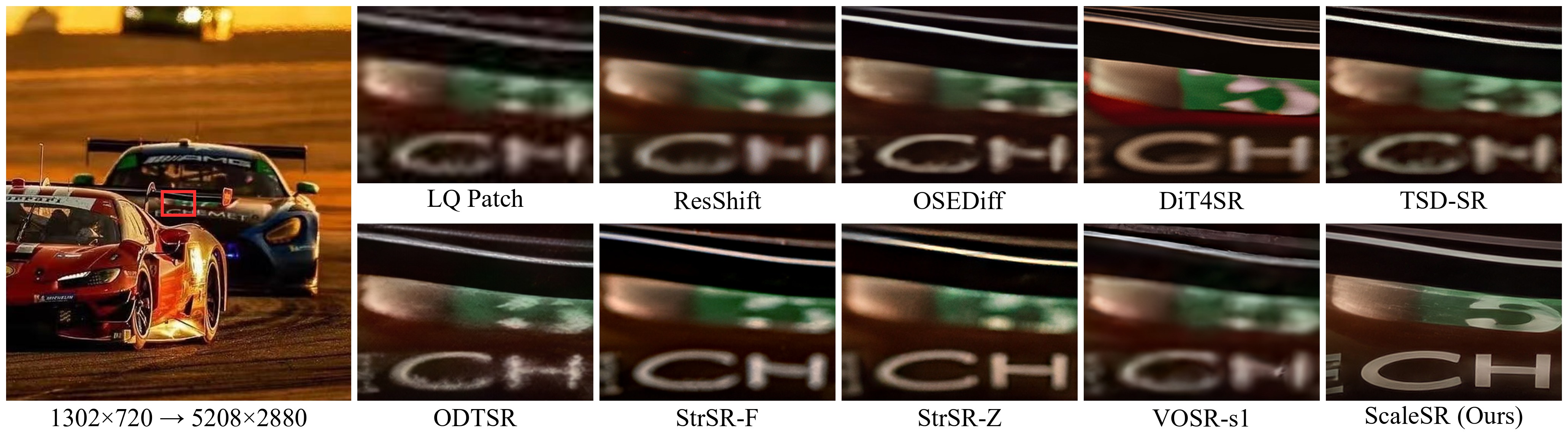}}{(d) RealDeg, social media 0045}
  \suppvisual{\includegraphics[width=\linewidth]{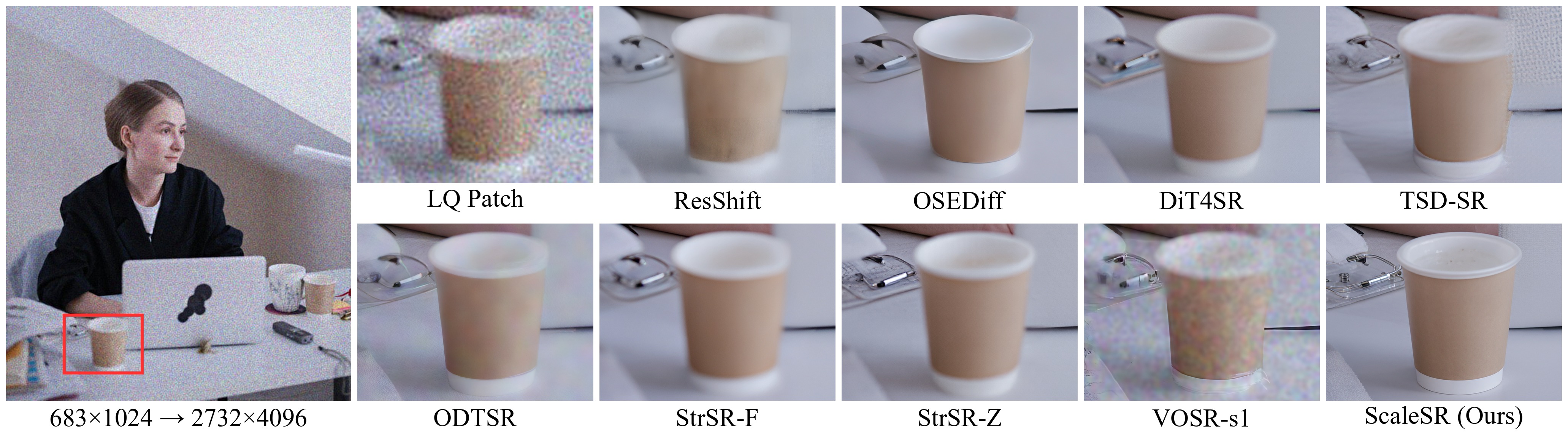}}{(e) SynMix-2K8K, 4KLSDB 144268, longer side 4096 px}
  \suppvisual{\includegraphics[width=\linewidth]{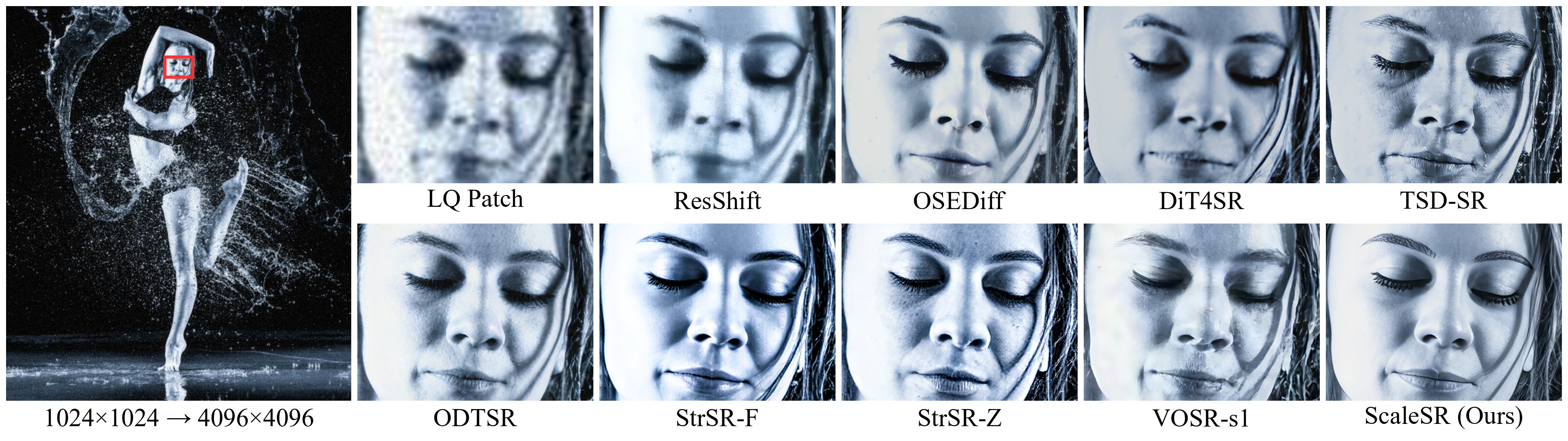}}{(f) Syn4K-50, image 0032}
  \vspace{-6pt}
  \caption{\textbf{Qualitative comparisons at high resolution.} Zoom in to see the fine details.}
  \label{supp:fig:visual2}
}]\null

\clearpage
\subsection{Sampling Steps and Tiling}\label{supp:steps}

At 4K, every baseline except SUPIR runs its generator on tiles (\cref{supp:tab:methods}), so the generator sees only a part of most images, and neighboring tiles compute their overlap more than once.
SUPIR tiles only its VAE, and \ours{} processes the whole image in a single forward pass.
VOSR-s1 is the one-step model of the first VOSR release (\texttt{VOSR\_1.4B\_os}), the model evaluated in its paper.\fillend

\par\medskip\noindent
\begin{minipage}{\linewidth}
  \centering\supptabletype\footnotesize\setlength{\tabcolsep}{3pt}%
  \caption{\textbf{Sampling steps and tiling at 4K.} Tile and overlap are given in pixels of the $\times4$ output, where a latent tile of $n$ covers $8n$ pixels. Neighboring tiles share the overlap and compute it more than once. In the tiled VAE of SeeSR, SUPIR, OSEDiff, DiT4SR and TSD-SR, the overlap is a border of neighboring pixels added around each tile and cropped after the VAE. ResShift, SinSR and StrSR run the whole pipeline, VAE included, on each tile.\fillend}
  \label{supp:tab:methods}
  \begin{tabular*}{\linewidth}{@{\extracolsep{\fill}}lcrrrrrr@{}}
    \toprule
     & & \multicolumn{2}{c}{Generator} & \multicolumn{2}{c}{VAE encoder} & \multicolumn{2}{c}{VAE decoder} \\
    \cmidrule(lr){3-4}\cmidrule(lr){5-6}\cmidrule(l){7-8}
    Method & Steps & Tile & Overlap & Tile & Overlap & Tile & Overlap \\
    \midrule
    ResShift & 4  & 1024 & 128 & 1024 & 128 & 1024 & 128 \\
    SeeSR    & 50 & 768  & 32  & 1024 & 64  & 1024 & 176 \\
    SUPIR    & 50 & \multicolumn{2}{c}{whole image} & 512 & 64 & 512 & 176 \\
    SinSR    & 1  & 2048 & 256 & 2048 & 256 & 2048 & 256 \\
    OSEDiff  & 1  & 768  & 256 & 1024 & 64  & 1792 & 176 \\
    HYPIR    & 1  & 512  & 256 & 512  & 256 & 512  & 256 \\
    DiT4SR   & 40 & 512  & 192 & 1024 & 64  & 1792 & 176 \\
    TSD-SR   & 1  & 512  & 64  & 1024 & 64  & 1792 & 176 \\
    ODTSR    & 1  & 512  & 128 & 512  & 128 & 512  & 128 \\
    StrSR-F  & 1  & 1024 & 64  & 1024 & 64  & 1024 & 64  \\
    StrSR-Z  & 1  & 1024 & 64  & 1024 & 64  & 1024 & 64  \\
    VOSR-s1  & 1  & 512  & 64  & 512  & 64  & 512  & 64  \\
    \midrule
    \rowcolor{ours} \textbf{\ours{} (Ours)} & 1 & \multicolumn{2}{c}{whole image} & \multicolumn{4}{c}{no VAE} \\
    \bottomrule
  \end{tabular*}
\end{minipage}

\section{Variable Euler Step}\label{supp:ves}

This section specifies the three parts of Variable Euler Step (VES) that \cref{sec:ves} leaves open, namely the filter bank, the gate and the auxiliary loss, and fills in the steps that the analysis of \cref{sec:ves} skips.
It closes with a comparison of the learned step sizes with constant ones and the definitions behind \cref{fig:ves_steps} of the main paper.\fillend

\paragraph{Filter bank.}
Let $G_\sigma$ denote Gaussian low-pass filtering with standard deviation $\sigma$ in pixels.
The filter is separable, its kernel has a radius of $3\sigma$, and the image is reflected at its borders.
VES uses $B$ bands built from increasing standard deviations $\sigma_1<\dots<\sigma_{B-1}$,
\begin{equation}
\begin{aligned}
  P_0&=\mathrm{Id}-G_{\sigma_1}, \qquad P_{B-1}=G_{\sigma_{B-1}},\\
  P_b&=G_{\sigma_b}-G_{\sigma_{b+1}} \quad\text{for } 0<b<B-1,
\end{aligned}
  \label{supp:eq:bands}
\end{equation}
so that band 0 is the finest and band $B-1$ is a low-pass residual.
The sum telescopes to $\sum_b P_b=\mathrm{Id}$.

\paragraph{Gate.}
A cell $k$ is the $p\times p$-pixel area of one generation token.
For each token, the gate reads two vectors of the hidden size $d$ of the backbone.
The first is the input embedding of the token to the transformer, the sum of its patch embedding, the time embedding and the noise-scale embedding.
The second is its final hidden state in the generation branch after the last normalization layer.
Each vector is normalized by its root mean square without learned parameters, and the two are concatenated into $\mathbf{h}_k\in\mathbb{R}^{2d}$.
A two-layer MLP $g_\psi$ with a GELU activation maps $\mathbf{h}_k$ to $B$ values, and the step sizes of the cell are
\begin{equation}
  (s_{0,k},\dots,s_{B-1,k})=\mathbf{1}-\operatorname{sigmoid}\big(g_\psi(\mathbf{h}_k)\big).
  \label{supp:eq:gate}
\end{equation}
The last layer of $g_\psi$ is initialized with zero weights and a bias $\gamma<0$, so every step size starts at $1-\operatorname{sigmoid}(\gamma)$, close to the full step.
The maps $\mathbf{s}_b$ of \cref{eq:step} are the bilinear interpolation of the per-cell values $s_{b,k}$ to pixel resolution.

\paragraph{Auxiliary loss.}
With the band energy $E_{b,k}$ of \cref{sec:ves}, the auxiliary loss normalizes the weighted squared error to the target of \cref{eq:proj} by the total energy,
\begin{equation}
  \Lstep=\frac{\sum_{b,k}E_{b,k}\,\big(s_{b,k}-s^{\ast}_{b,k}\big)^2}{\sum_{b,k}E_{b,k}}.
  \label{supp:eq:lstep}
\end{equation}
It is a loss on step sizes, not on pixels, and it uses the values $s_{b,k}$ before interpolation.
A cell and band with zero update energy receive zero weight.
The inner products and energies leave out a margin of $m$ pixels at the border of each training view, while the cells keep their alignment with the tokens.
Besides treating the energies and targets as constants, $\Lstep$ also detaches the gate inputs $\mathbf{h}_k$.
The other losses of \cref{eq:objective} are computed on the output of \cref{eq:step} and propagate gradients through the gate into the network.\fillend

\paragraph{Analysis.}
This paragraph fills in the steps behind the two results that \cref{sec:ves} states: VES as a band-wise fraction of the Euler step of \cref{eq:euler}, and the bound of \cref{eq:bound}.

\emph{Time convention.}
On the path $\mathbf{x}_t=(1-t)\,\mathbf{x}_0+t\,\boldsymbol{\epsilon}$ of \cref{sec:ves}, $t=0$ is the clean image and $t=1$ is noise.
JiT~\cite{jit} writes the same path with the time variable $u=1-t$, so that $u=1$ is the clean image and $\tstar$ corresponds to $u=1-\tstar$.

\emph{Velocity and Euler step.}
Differentiating the path gives $\mathbf{v}=\boldsymbol{\epsilon}-\mathbf{x}_0$, and eliminating $\boldsymbol{\epsilon}$ with the path gives $\mathbf{v}=(\mathbf{x}_t-\mathbf{x}_0)/t$ for $t>0$.
Replacing $\mathbf{x}_0$ by the prediction $\hat{\bx}_0$ gives the velocity of \cref{sec:ves}, and a step of length $\Delta\in[0,t]$ toward $t=0$ gives \cref{eq:euler}.

\emph{VES as a band-wise Euler step.}
As the one-step model treats its input as the state at $\tstar$, we set $\bx_t=\by$, $t=\tstar$ and $\hat{\bx}_0=\bd$.
The full step $\Delta=\tstar$ then lands exactly on $\bd$, the output of \cref{eq:onestep}, whereas a shorter step stops the same move early, at time $\tstar-\Delta$.
VES takes this step separately in every band and cell.
Following the velocity obtained at $\tstar$ for a length $\Delta_{b,k}=s_{b,k}\,\tstar$ only, the band $b$ in cell $k$ becomes $P_b\,\by+\tfrac{\Delta_{b,k}}{\tstar}\,P_b(\bd-\by)$, and summing over the bands gives \cref{eq:step}.
The step size $s_{b,k}$ is thus the fraction of the full Euler step that this band takes in this cell, and it fixes the time $\tstar-\Delta_{b,k}$ at which the band stops.\fillend

\emph{Target and bound.}
Write $\mathbf{g}=P_b(\bd-\by)$ and $\mathbf{a}=P_b(\bx-\by)$, so that $E_{b,k}=\|\mathbf{g}\|_k^2$, where $\langle\cdot,\cdot\rangle_k$ and $\|\cdot\|_k$ are taken over the pixels of cell $k$.
For a step size $s$ that is constant over a cell with $E_{b,k}>0$, the band-wise error of \cref{eq:bound} expands as
\begin{equation}
\begin{aligned}
  e_{b,k}(s)&=\|s\,\mathbf{g}-\mathbf{a}\|_k^2
   =E_{b,k}\,s^2-2s\,\langle\mathbf{a},\mathbf{g}\rangle_k+\|\mathbf{a}\|_k^2\\
  &=E_{b,k}\,\big(s-\tilde{s}_{b,k}\big)^2+C_{b,k},
\end{aligned}
\label{supp:eq:quad}
\end{equation}
with $\tilde{s}_{b,k}=\langle\mathbf{a},\mathbf{g}\rangle_k/E_{b,k}$ and $C_{b,k}=\|\mathbf{a}\|_k^2-E_{b,k}\,\tilde{s}_{b,k}^{\,2}$.
This is a convex quadratic in $s$, so its minimizer over $[0,1]$ is $\tilde{s}_{b,k}$ clipped to $[0,1]$, which is the target $s^{\ast}_{b,k}$ of \cref{eq:proj}.
Since $0$ and $1$ lie in this interval, $e_{b,k}(s^{\ast}_{b,k})\le e_{b,k}(0)=\|P_b(\by-\bx)\|_k^2$ and $e_{b,k}(s^{\ast}_{b,k})\le e_{b,k}(1)=\|P_b(\bd-\bx)\|_k^2$, which is the bound of \cref{eq:bound}.
The target is thus the least-squares stopping time along this Euler step.
The bound holds for the target, which requires the HQ image and is constant over each cell. At inference, the step sizes come from the gate, which is trained to approximate the target, and are then interpolated across neighboring cells.\fillend

\begin{figure}[t]
  \centering
  \includegraphics[width=\linewidth]{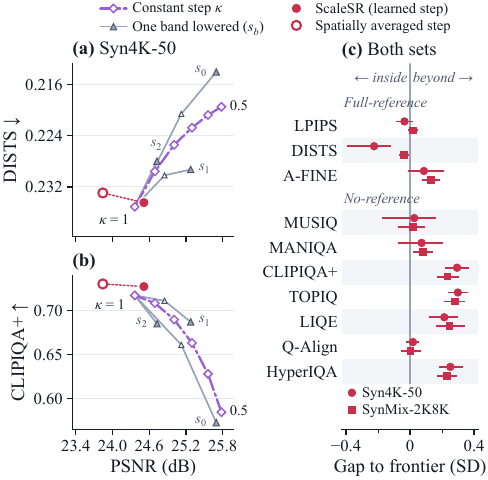}
  \caption{\textbf{Learned and constant step sizes.} (a) DISTS and (b) CLIPIQA+ against PSNR on Syn4K-50, better toward the top. The spatially averaged step replaces the step-size maps of \ours{} by their per-image, per-band means. (c) Gap of \ours{} to the best constant step with at least its PSNR on both sets, in per-image standard deviations, with 95\% bootstrap intervals.}
  \label{supp:fig:pd}
\end{figure}

\paragraph{Learned and constant step sizes.}
\Cref{supp:fig:pd} asks whether a single constant step size could replace the learned maps.
The reference is a frontier of constant steps, obtained from the variant trained without VES by scaling its update with one constant $\kappa$ between 1 and 0.5.
Among the constant steps that reach at least the PSNR of \ours{}, none matches \ours{} on CLIPIQA+, TOPIQ-NR, LIQE or HyperIQA, where \ours{} lies beyond the frontier by 0.21 to 0.30 per-image standard deviations on both Syn4K-50 and SynMix-2K8K.
\ours{} lies on the frontier for LPIPS, MUSIQ and Q-Align, and is worse than the frontier on DISTS.
Replacing the learned maps of \ours{} by their per-image, per-band means lowers the PSNR by 0.67\,dB on Syn4K-50, which shows that the trained network depends on the spatial variation of the step sizes, not only on their level per band.

\paragraph{Step sizes learned by VES.}
Panel (a) of \cref{fig:ves_steps} shows two images: the one with the median rank correlation between step size and gradient energy, and the one with the most varied steps.
In (b), the horizontal axis is $\log_{10}(\eta_k+0.01)$, where $\eta_k$ is the mean squared gradient of the ground-truth luminance in cell $k$, and the step sizes of each band are averaged within the deciles of $\eta_k$ of each image and then over the images.
Panel (c) splits the variance of $s_{b,k}$ into between-band, between-image and within-image parts.

\section{Scale Localized Restoration}\label{supp:slr}

\cref{sec:slr} defines Scale Localized Restoration (SLR) by the window of \cref{eq:window} and the condition of \cref{eq:wmc}.
This section gives the values that the noise-scale condition takes, describes the sliding-window attention as implemented, and defines the region probe of \cref{fig:twoobs,fig:slr_features}.\fillend

\paragraph{Noise-scale conditioning of the backbone.}
SenseNova-U1.5~\cite{sensenova} computes a normalized noise scale from the number $n$ of generation tokens,
\begin{equation}
  \nu(n)=\tfrac{1}{16}\min\!\big(\sqrt{n/64},\,16\big),
  \label{supp:eq:nu}
\end{equation}
which grows with $n$ and reaches its cap of one at $n=16384$ tokens.
A frozen embedder, a sinusoidal encoding followed by an MLP, maps $\nu$ to a vector that is added to the time embedding of every generation token at the input of the generation branch.
The backbone sets $n=N$, the number of tokens of the whole image, so its condition depends on the output size as listed in \cref{supp:tab:nu}.
Fine-tuning uses views of one window, $w\times w$ tokens, and therefore always sees one and the same noise-scale condition $\nu(w^2)$.\fillend

\begin{table}[t]
  \centering
  \footnotesize
  \setlength{\tabcolsep}{4pt}
  \caption{\textbf{Noise scale at typical output sizes.} $\nu(N)$ of \cref{supp:eq:nu} is computed from the whole image by the backbone and $\nu(w^2)$ from the window by \ours{}, with $w=16$. The $3840\times2160$ output is padded to $120\times68$ tokens.}
  \label{supp:tab:nu}
  \begin{tabularx}{\linewidth}{@{}lCCC@{}}
    \toprule
    Output size (px) & $N$ & $\nu(N)$ & $\nu(w^2)$ \\
    \midrule
    $512\times512$   & 256   & 0.125 & 0.125 \\
    $1024\times1024$ & 1024  & 0.25  & 0.125 \\
    $2048\times2048$ & 4096  & 0.5   & 0.125 \\
    $3840\times2160$ & 8160  & 0.71  & 0.125 \\
    $4096\times4096$ and larger & $\geq16384$ & 1 & 0.125 \\
    \bottomrule
  \end{tabularx}
\end{table}

\paragraph{Window-matched noise-scale conditioning.}
\cref{eq:wmc} evaluates \cref{supp:eq:nu} at the $w^2$ tokens of a window instead of the $N$ tokens of the image.
Every output size then receives $\nu(w^2)$, so the condition stays at its fine-tuning value.

\begin{table*}[t]
  \centering
  \footnotesize
  \setlength{\tabcolsep}{4pt}
  \caption{\textbf{Notation of the main paper.} Ref.: where the symbol is first used.}
  \label{supp:tab:notation}
  \begin{tabularx}{\linewidth}{@{}lLl@{\hspace{2.5em}}lLl@{}}
    \toprule
    Symbol & Meaning & Ref. & Symbol & Meaning & Ref. \\
    \midrule
    $N$ & number of image tokens, $N=H_t\times W_t$ & \cref{sec:prelim} & $\pred^{(1)},\pred^{(2)}$ & final outputs of the two views & \cref{eq:cons} \\
    $p$ & side of a token in pixels & \cref{sec:prelim} & $\Omega$ & overlap of the two views & \cref{eq:cons} \\
    $c$ & fixed text prompt & \cref{sec:prelim} & $G_{\sigma_c}$ & Gaussian low-pass filtering of the consistency loss & \cref{eq:cons} \\
    $\bx$ & HQ image & \cref{sec:prelim} & $\pred$ & final output & \cref{eq:step} \\
    $\by$ & input, the LQ image upsampled to output size & \cref{sec:prelim} & $P_b$ & $b$-th of $B$ bands, $b=0$ the finest & \cref{eq:step} \\
    $\tstar$ & fixed time of the one-step model & \cref{eq:onestep} & $\mathbf{s}_b$, $s_{b,k}$ & step-size map of band $b$ and its value in cell $k$ & \cref{eq:step} \\
    $\bd$ & prediction of the network & \cref{eq:onestep} & $k$ & cell of $p\times p$ px, the area of one token & \cref{sec:ves} \\
    $w$ & side of the window in tokens & \cref{sec:prelim} & $s^{\ast}_{b,k}$ & target step size & \cref{eq:proj} \\
    $\win(i)$ & window of token $i$ & \cref{eq:window} & $\Delta$ & length of the Euler step, $\Delta_{b,k}=s_{b,k}\,\tstar$ & \cref{eq:euler} \\
    $\nu$ & normalized noise scale & \cref{sec:prelim} & $\lambda_{\mathrm{low}},\dots,\lambda_s$ & loss weights & \cref{eq:objective} \\
    \bottomrule
  \end{tabularx}
\end{table*}

\paragraph{Sliding-window attention as implemented.}
In the interior, the window $\win(i)$ of \cref{eq:window} for the token at row $r$ and column $u$ spans rows $r-w/2$ to $r+w/2-1$ and columns $u-w/2$ to $u+w/2-1$.
Near a border the clipping in \cref{eq:window} shifts the window inward, so along every axis of at least $w$ tokens it covers exactly $w$ tokens and is never wrapped or padded.
Rows and columns are clipped independently, so non-square images need no special treatment, and an axis shorter than $w$ tokens is attended in full.\fillend

Every image query also attends to all keys of the fixed text prompt, and one softmax normalizes over its window keys and the text keys together.
Text tokens are not queries in this pass, so they do not attend to image tokens.
At inference the windows are realized with a block-sparse attention mask.

\paragraph{Region probe.}
\Cref{fig:twoobs,fig:slr_features} use Syn4K-50, and \cref{fig:teaser}(b) shows one of its images.
For an image side $S$ from 512 to 4096, the model restores the centered LQ crop of side $S/4$, and only the central $512\times512$ region of the output is scored.
The four settings combine sliding-window or full attention with the window-matched or whole-image condition, and \emph{Neither} is the backbone itself.
\Cref{fig:twoobs} plots the metric of the scored region at side $S$ minus that at $S=512$, with 95\% bootstrap intervals over the images.\fillend

\Cref{fig:slr_features} plots the cosine similarity of the token features of the region to those at $S=512$, averaged over the central $8\times8$ tokens, against $S$ in (a) and against the depth in (b).

\section{Inter View Prediction Matching}\label{supp:ivpm}

This section specifies how the two views of \cref{sec:ivpm} are drawn and how the loss of \cref{eq:cons} is computed.

\begin{table}[t]
  \centering
  \footnotesize
  \setlength{\tabcolsep}{2.5pt}
  \caption{\textbf{Peak memory of the VAE at 4K} (GiB, allocated), encoding one $4096\times4096$ image and decoding its latent with the VAE alone on one A100 80GB GPU at batch size 1. Tiled: tiled encoding and decoding. A range spans the methods of a row. OOM: out of memory on the 80\,GB GPU.\fillend}
  \label{supp:tab:vae}
  \begin{tabularx}{\linewidth}{@{}lLcccc@{}}
    \toprule
    & & \multicolumn{2}{c}{Whole image} & \multicolumn{2}{c}{Tiled} \\
    \cmidrule(lr){3-4}\cmidrule(l){5-6}
    VAE & Methods & Enc. & Dec. & Enc. & Dec. \\
    \midrule
    VQ-f4 & ResShift, SinSR & OOM & OOM & 7.1--8.4 & 12.3--20.6 \\
    SD 2.1 & SeeSR, OSEDiff, HYPIR & OOM & OOM & 0.6--2.9 & 1.0--16.0 \\
    SDXL & SUPIR & OOM & OOM & 0.9 & 1.7 \\
    SD3 & TSD-SR, DiT4SR & OOM & OOM & 2.9 & 16.0 \\
    Qwen-Image 3D & ODTSR & OOM & OOM & 1.1 & 1.0 \\
    FLUX.2/Z-Image & StrSR-F, StrSR-Z & OOM & OOM & 2.3 & 3.7 \\
    Qwen-Image 2D & VOSR-s1 & 24.4 & OOM & 0.8 & 1.1 \\
    \bottomrule
  \end{tabularx}
\end{table}

\paragraph{Views.}
Each view is one window, $L\times L$ pixels with $L=wp$. From a training image, after the random rescaling of \cref{supp:alg:train}, we crop a region that has the aspect ratio of the image. Its area is drawn log-uniformly between the area of the smallest such region whose sides are both at least $L$ and the area of the whole image, and its position is uniform. The region is degraded with the training degradation (\cref{supp:data}). The first view is placed uniformly inside the region, and the second is displaced from it by at most $\delta$ pixels along each axis, drawn uniformly among the displacements that keep it inside the region. The two views thus overlap in at least $(L-\delta)\times(L-\delta)$ pixels, and a location in the overlap is shifted by at most $\delta/p$ tokens between them. Both views are restored in the same batch by the same model.

\paragraph{Loss.}
The filtering $G_{\sigma_c}$ of \cref{eq:cons} is a Gaussian of standard deviation $\sigma_c$ pixels, implemented like the filters of \cref{supp:ves} and applied to each output over its whole extent. The overlap $\Omega$ is expressed in the coordinates of the region, so the same location addresses the same image content in both views, although it lies at different pixel positions in the two outputs. The absolute difference at a pixel is averaged over the three color channels, and the images take values in $[-1,1]$. Neither output is detached, so both views receive gradients.

\section{VAE Memory}\label{supp:vae}

\Cref{supp:tab:vae} measures the VAE of each compared method alone on one $4096\times4096$ image.
Decoding the whole latent runs out of memory for every VAE, and only the VAE of VOSR can encode the whole image.
All compared methods therefore tile the VAE at 4K (\cref{sec:setup}).
\ours{} has no VAE and processes the whole image in one forward pass, with a peak memory of 19.1\,GiB for the whole pass at $4096\times4096$ (\cref{fig:efficiency}, measured as in \cref{supp:protocol}).\fillend

\section{Implementation Details}\label{supp:impl}

\subsection{Backbone}\label{supp:backbone}

SenseNova-U1.5~\cite{sensenova} is a unified multimodal model with an understanding branch and a generation branch of the same shape (\cref{supp:tab:hparams}).
The generation branch works directly in pixel space, and in \ours{} the understanding branch only encodes the fixed prompt, once.\fillend

\begin{figure}[t]
\setlength{\intextsep}{0pt}
\begin{algorithm}[H]
\caption{One optimizer step of training.}\label{supp:alg:train}
\begin{algorithmic}[1]
\For{each of $R$ regions} \Comment{$2R$ views}
  \State $\bx\gets$ random HQ image scaled by $\rho\in[\rho_{\min},1]$
  \State $(\bx_R,\by_R)\gets\textsc{Region}(\bx)$ \Comment{crop, degrade}
  \State $\{(\by^{(j)},\bx^{(j)})\}_{j=1,2},\,\Omega\gets\textsc{Views}(\bx_R,\by_R)$
  \State $\bd^{(j)}\gets\net(\by^{(j)};\tstar,c)$ \Comment{$\nu(w^2)$}
  \State $\pred^{(j)}\gets\textsc{VES}(\by^{(j)},\bd^{(j)})$ \Comment{\cref{eq:step}}
  \State accumulate $\nabla\mathcal{L}$ \Comment{\cref{eq:objective}}
\EndFor
\State update LoRA weights and gate
\State update discriminator heads and EMA weights
\end{algorithmic}
\end{algorithm}
\vspace{6pt}
\begin{algorithm}[H]
\caption{Inference on a whole image.}\label{supp:alg:infer}
\begin{algorithmic}[1]
\Require LQ image $\mathbf{z}$, scale factor $f$
\State cache the keys and values of the prompt $c$ \Comment{once}
\State $\by\gets\textsc{Pad}_{p}\big(\textsc{Upsample}_f(\mathbf{z})\big)$ \Comment{edge replication}
\State $\bd\gets\net(\by;\tstar,c)$ \Comment{windows $\win(i)$, $\nu(w^2)$}
\State $\pred\gets\textsc{VES}(\by,\bd)$ \Comment{\cref{eq:step}}
\State $\pred\gets\textsc{AdaIN}\big(\textsc{Crop}(\pred),\mathbf{z}\big)$
\State \Return $\pred$ rounded to 8 bit
\end{algorithmic}
\end{algorithm}
\end{figure}

\subsection{Notation and Procedures}\label{supp:algos}

\Cref{supp:tab:notation} lists the symbols of \cref{sec:method}, \cref{supp:alg:train} states one optimizer step of training, and \cref{supp:alg:infer} the inference on a whole image, where a training view of $L\times L$ pixels is exactly one attention window of SLR, as described in \cref{supp:slr}.\fillend

\subsection{Hyperparameters}\label{supp:hparams}

\Cref{supp:tab:hparams} lists the hyperparameters of \ours{} together with the backbone, and the box \emph{Text prompt $c$} gives the prompt used for every image in training and at inference.\fillend

\par\smallskip
\begin{tcolorbox}[colback=gray!4, colframe=gray!55, colbacktitle=gray!16, coltitle=black,
  boxrule=0.4pt, arc=1.5pt, left=4pt, right=4pt, top=3pt, bottom=3pt, toptitle=1.5pt, bottomtitle=1.5pt,
  title={Text prompt $c$}, fonttitle=\footnotesize\bfseries]
\footnotesize\noindent
Faithfully restore and enhance the degraded image with high realism and fidelity. Preserve the original content, structure, composition, identity, scene layout, colors, and lighting. Recover natural fine details, realistic textures, clean edges, and clear high-frequency details while reducing blur, noise, compression artifacts, and distortion. Preserve facial identity and natural human features in portraits, and preserve realistic textures and spatial layout in landscapes and natural scenes. Photo-realistic, clean, crisp, and naturally sharp, with balanced contrast and natural color reproduction. No hallucinated details, no unnatural textures, no geometric deformation, and no semantic changes.
\end{tcolorbox}

\begin{table}[t]
  \centering
  \footnotesize
  \setlength{\tabcolsep}{4pt}
  \renewcommand{\arraystretch}{1.1}%
  \caption{\textbf{Backbone and hyperparameters of \ours{}.} SLR adds no parameters to the backbone network itself.\fillend}
  \label{supp:tab:hparams}
  \begin{tabularx}{\linewidth}{@{}l>{\raggedright\arraybackslash}X@{}}
    \toprule
    Setting & Value \\
    \midrule
    \rowcolor{gray!12}\multicolumn{2}{@{}l@{}}{\textbf{Backbone}, SenseNova-U1.5~\cite{sensenova}} \\
    Layers per branch & 42 \\
    Hidden size $d$ & 4096 \\
    Heads: query, key-value & 32, 8 \\
    MLP & SwiGLU, width 12288 \\
    Patch embedding & $16\times16$ px, then $2\times2$ merge \\
    Token side $p$ & 32 px \\
    Output head & $3\times32\times32$ px per token \\
    Embeddings per token & time, noise scale (\cref{supp:slr}) \\
    Parameters & 17.5B, of which 8.2B generation side \\
    Weight precision & BF16 \\
    \rowcolor{gray!12}\multicolumn{2}{@{}l@{}}{\textbf{Fine-tuning}} \\
    LoRA~\cite{lora} rank, $\alpha$ & 64, 64 \\
    LoRA targets & $q$, $k$, $v$, $o$, MLP \\
    Trainable parameters & 203.7M (LoRA), 2.1M (gate) \\
    Other weights & frozen \\
    $\tstar$ & 0.5 \\
    \rowcolor{gray!12}\multicolumn{2}{@{}l@{}}{\textbf{SLR} (\cref{supp:slr})} \\
    Window $w$ & 16 tokens \\
    \rowcolor{gray!12}\multicolumn{2}{@{}l@{}}{\textbf{VES} (\cref{supp:ves})} \\
    Bands $B$; $\sigma_1,\sigma_2,\sigma_3$ & 4; 1, 2, 4 px \\
    Gate hidden width & 256 \\
    Gate initial bias $\gamma$ & $-2$ (initial step $\approx0.88$) \\
    Gate precision & FP32 \\
    Margin of $\Lstep$, $m$ & 16 px \\
    \rowcolor{gray!12}\multicolumn{2}{@{}l@{}}{\textbf{IVPM} (\cref{supp:ivpm})} \\
    View side $L=wp$ & 512 px \\
    Max.\ displacement $\delta$ & 128 px \\
    Filter $\sigma_c$ & 2 px \\
    \rowcolor{gray!12}\multicolumn{2}{@{}l@{}}{\textbf{Optimization}} \\
    Optimizer & AdamW, $\beta=(0.9,\,0.999)$, $\epsilon=10^{-8}$ \\
    Weight decay & $10^{-4}$ \\
    Learning rate, LoRA & $10^{-4}$ \\
    Learning rate, gate & $10^{-3}$ \\
    Learning rate, discriminator & $5\times10^{-5}$ \\
    Warm-up & 200 steps \\
    Gradient clipping & 1.0 \\
    Training precision & BF16 \\
    \rowcolor{gray!12}\multicolumn{2}{@{}l@{}}{\textbf{Batch and schedule}} \\
    GPUs $\times$ accumulation & $2\times4$ \\
    Regions per step $R$ & 8 (16 views) \\
    Rescaling range $[\rho_{\min},1]$ & $[0.5,\,1]$ \\
    Steps & 5000 \\
    EMA decay & 0.998 \\
    \rowcolor{gray!12}\multicolumn{2}{@{}l@{}}{\textbf{Loss weights}} \\
    $\lambda_{\mathrm{low}}$, $\lambda_{\mathrm{per}}$, $\lambda_{\mathrm{adv}}$ & 3, 3, 0.575 \\
    $\lambda_c$, $\lambda_s$ & 0.34, 0.1 \\
    Discriminator loss weight & 0.3 \\
    \bottomrule
  \end{tabularx}
\end{table}

\subsection{Losses}\label{supp:losses}

All terms of \cref{eq:objective} except $\Lstep$ are computed on the final output $\pred$ of \cref{eq:step}, with the weights of \cref{supp:tab:hparams}.
\begin{itemize}
  \setlength{\itemsep}{1pt}
  \item $\Llow$: $L_1$ distance after a Gaussian low-pass filter ($13\times13$, $\sigma=3.5$ px) applied to both images, following the blurred reconstruction loss of TADSR~\cite{tadsr2026zhang}.\fillend
  \item $\Lper$: DISTS-style loss~\cite{dists2020ding} similar to that of OMGSR~\cite{omgsr}, computed on the deep features of a frozen pretrained ConvNeXt-V2-Huge network~\cite{convnextv2}.\fillend
  \item $\Ladv$: discriminator as in OMGSR~\cite{omgsr}, with trainable heads on a frozen DINOv3 ConvNeXt-L~\cite{dinov3}.
  \item $\Lcons$ and $\Lstep$: \cref{supp:ivpm,supp:ves}.
\end{itemize}

\section{Datasets}\label{supp:data}

\Cref{supp:tab:datasets} lists the test sets in two groups.
The five public sets of moderate resolution have outputs of at most 1728~px, and only two of them have ground truth.
At high resolution, the public RealDeg tests real degradations at 4K-class sizes without ground truth, so no public set allows full-reference evaluation at 4K and beyond.
We therefore build two paired benchmarks, Syn4K-50 and SynMix-2K8K, which test complementary aspects of restoration far above the training scale of \ours{}.
Their LQ inputs are synthesized with the Real-ESRGAN degradation~\cite{realesrgan} at $\times4$, and none of their ground-truth images is part of the training data.
\Cref{supp:tab:gtnr} lists the no-reference scores of their ground truth together with those of DRealSR and RealSR.\fillend

\begin{table}[t]
  \centering
  \footnotesize
  \setlength{\tabcolsep}{4pt}
  \caption{\textbf{Test sets.} $^\dagger$Built in this work. Sizes in px. A range gives the smallest and largest longer side, and for RealDeg the lower bound is on the shorter side of each image.\fillend}
  \label{supp:tab:datasets}
  \begin{tabularx}{\linewidth}{@{}lrCCcc@{}}
    \toprule
    Set & Images & LQ size & Output size & Scale & GT \\
    \midrule
    \rowcolor{gray!12}\multicolumn{6}{@{}l@{}}{\textbf{Moderate resolution}} \\
    DRealSR & 93 & $128^2$ & $512^2$ & $\times4$ & yes \\
    RealSR & 100 & $128^2$ & $512^2$ & $\times4$ & yes \\
    RealLR200 & 200 & 100--432 & 400--1728 & $\times4$ & no \\
    RealLQ250 & 250 & $256^2$ & $1024^2$ & $\times4$ & no \\
    RealPhoto60 & 60 & $512^2$ & $1024^2$ & $\times2$ & no \\
    \rowcolor{gray!12}\multicolumn{6}{@{}l@{}}{\textbf{High resolution}} \\
    RealDeg & 238 & $\geq720$ & $\geq2880$ & $\times4$ & no \\
    Syn4K-50$^\dagger$ & 50 & $1024^2$ & $4096^2$ & $\times4$ & yes \\
    SynMix-2K8K$^\dagger$ & 65 & 512--1920 & 2048--7680 & $\times4$ & yes \\
    \bottomrule
  \end{tabularx}
\end{table}

\paragraph{Training data.}
HFAID is the High-Fidelity Aesthetic Image Dataset introduced with RAP-SR \cite{rapsr2025wang}. Its images are selected from about one million images by a quality-driven pipeline. We synthesize the LQ inputs from these images with the second-order Real-ESRGAN degradation \cite{realesrgan} at $\times4$. We refer to this setting as the training degradation.

\paragraph{Public test sets.}
DRealSR \cite{drealsr} and RealSR \cite{realsr} contain LQ and ground-truth pairs captured with real cameras, of which we use the center crops, and RealLR200 \cite{seesr2024wu}, RealLQ250 \cite{dreamclear2024ai} and RealPhoto60 \cite{supir2024yu} are real low-quality images without ground truth.
These five sets are the common benchmarks of real-world super-resolution at moderate output sizes.

\paragraph{RealDeg: real degradations at 4K.}
RealDeg, introduced with FaithDiff \cite{faithdiff2025chen}, contains 238 real images with unknown degradations: 60 old photographs, 60 images repeatedly uploaded and processed on social media platforms, and 118 stills of classic films.
At $\times4$ every output has a shorter side of at least 2880~px and the largest is $6976\times4096$, so RealDeg tests whole-image restoration at 4K under real degradations and complements the two paired benchmarks below.
It is evaluated with the no-reference metrics (\cref{tab:main_realdeg}).

\paragraph{Syn4K-50: performance at 4K.}
Syn4K-50 measures restoration at the standard 4K size.
Its 50 ground-truth images are DIV4K-50, released with 4KAgent \cite{fourkagent} and drawn from the high-quality collection Aesthetic-4K \cite{diffusion4k2025zhang}, used at their native size.
All inputs are $1024\times1024$ and all outputs $4096\times4096$, compared with all twelve metrics.
Syn4K-50 is the high-resolution benchmark of the comparison and ablations of the main paper, and its native 4K ground truth also supports the region analyses of \cref{supp:slr}.\fillend

\paragraph{SynMix-2K8K: scaling beyond 4K.}
SynMix-2K8K measures whether restoration holds as the output grows beyond 4K and departs from a square.
Its 65 ground-truth images come from the high-resolution collections DIV8K \cite{div8k2019gu} (34 images), 4KLSDB \cite{fourklsdb2026zhu} (26) and the validation set of LSDIR \cite{lsdir} (5).
Each is downscaled with its aspect ratio kept to a longer side of 2048 (15 images), 4096 (20), 6144 (15) or 7680~px (15), so that the set spans four output sizes, three sources, and landscape and portrait images.
The non-square images also exercise the border handling of the sliding window (\cref{supp:slr}).
SynMix-2K8K provides the full quantitative comparison of \cref{supp:tab:fr}.\fillend

\paragraph{Why these benchmarks test \ours{}.}
\ours{} is fine-tuned on views of $512\times512$ pixels, with LQ views of $128\times128$, and restores the whole image at test time.
The outputs of Syn4K-50 are 8 times larger per side, 64 times in pixel count, and those of SynMix-2K8K up to 15 times along the longer side, about 150 times in pixel count, and the LQ inputs exceed the training views by the same factors.
Both benchmarks have ground truth at these sizes, so fidelity and perceptual quality are measured on the full restored image, and SynMix-2K8K evaluates the same model across four output sizes, from 2048 to 7680~px on the longer side.

\begin{table}[t]
  \centering
  \footnotesize
  \setlength{\tabcolsep}{4pt}
  \caption{\textbf{No-reference scores of the ground-truth images.}}
  \label{supp:tab:gtnr}
  \begin{tabular*}{\linewidth}{@{\extracolsep{\fill}}lcccc@{}}
    \toprule
    Metric & DRealSR & RealSR & Syn4K-50 & SynMix-2K8K \\
    \midrule
    MUSIQ$\uparrow$    & 50.56  & 57.46  & 30.71  & 44.73 \\
    MANIQA$\uparrow$   & 0.5589 & 0.6016 & 0.5252 & 0.5609 \\
    CLIPIQA+$\uparrow$ & 0.5328 & 0.5486 & 0.5400 & 0.5976 \\
    TOPIQ-NR$\uparrow$ & 0.3931 & 0.4139 & 0.3805 & 0.4715 \\
    LIQE$\uparrow$     & 2.115  & 2.672  & 1.663  & 2.845 \\
    Q-Align$\uparrow$  & 2.700  & 3.024  & 4.587  & 4.521 \\
    HyperIQA$\uparrow$ & 0.4134 & 0.4509 & 0.3921 & 0.4958 \\
    \bottomrule
  \end{tabular*}
\end{table}

\begin{table*}[t]
  \centering
  \footnotesize
  \setlength{\tabcolsep}{4pt}
  \caption{\textbf{\ours{} and closely related methods.} ``--'': not part of the method.}
  \label{supp:tab:related}
  \begin{tabularx}{\linewidth}{@{}lllllL@{}}
    \toprule
    Method & Task & Steps & Space & Attention at test resolution & Size-dependent condition \\
    \midrule
    \rowcolor{gray!12}\multicolumn{6}{@{}l@{}}{\textbf{Restoring an ultra-high-resolution image}} \\
    DreamSR~\cite{dreamsr} & UHR super-resolution & multi-step & latent & within each tile, tiles fused & -- \\
    OP4KSR~\cite{op4ksr2026deng} & 4K super-resolution & one & compressed latent & global over the whole image & -- \\
    \rowcolor{gray!12}\multicolumn{6}{@{}l@{}}{\textbf{Keeping a diffusion transformer at its training scale}} \\
    FreeSwim~\cite{freeswim} & video generation & multi-step & latent & sliding window of training size, full-attention branch & attention temperature (full branch) \\
    CLEAR~\cite{clear} & text-to-image generation & multi-step & latent & local, within a fixed radius & timestep shift disabled; RoPE and attention rescaled \\
    SeedVR2~\cite{seedvr2} & video restoration & one & latent & partitioned windows sized from a training-size proxy & -- \\
    \midrule
    \rowcolor{ours} \textbf{\ours{}} & super-resolution & one & pixel & sliding window of training size & noise scale, from the window \\
    \bottomrule
  \end{tabularx}
\end{table*}

\section{Evaluation Protocol}\label{supp:protocol}

\paragraph{Metrics.}
All metrics are computed on the whole 8-bit output with PyIQA~\cite{pyiqa}, and every value in the tables is the mean over all images of a test set.
PSNR and SSIM use the Y channel without border cropping, A-FINE crops the output and the ground truth at the right and bottom to multiples of 32~px, and MANIQA uses the model trained on PIPAL.\fillend

\paragraph{Runtime and memory.}
Runtime and memory are measured on one NVIDIA A100 80GB PCIe GPU at batch size 1.
All methods, including \ours{}, run in half precision (\cref{supp:tab:runtime}).
The released code of VOSR-s1 runs in FP32 and its paper times it in FP16, so we measure both and compare with the faster FP16 setting throughout.
\ours{} runs in BF16 with PyTorch 2.11, CUDA 12.8 and the released code at its default settings.
The time covers the whole restoration of an image, from the upsampling of the input to the color alignment of the output, and excludes disk I/O and model loading.
The memory is the peak that \texttt{nvidia-smi} reports for the whole process.
\Cref{supp:tab:runtime} lists the runtime of all thirteen methods, and each time reported there is a median over repeated timed runs.\fillend

\section{Relation to Closely Related Methods}\label{supp:related}

\Cref{supp:tab:related} places \ours{} among related methods along two questions: how to restore an ultra-high-resolution image as a whole, and how to keep a diffusion transformer at its training scale when the image is larger.\fillend

\paragraph{Restoring the whole image.}
Diffusion-based restoration of ultra-high-resolution images usually stays tile-based.
DreamSR~\cite{dreamsr} restores overlapping patches in several steps and fuses them, with a text prompt for each patch and one for the image.
OP4KSR~\cite{op4ksr2026deng} restores a 4K image in one step without tiles by working in a heavily compressed latent space with global attention, and it is fine-tuned on high-resolution images, most of them below 4K.
\ours{} also restores the whole image in one forward pass, but in pixel space without a VAE and with local attention, and it is fine-tuned only on $512\times512$ patches.\fillend

\paragraph{Staying at the training scale.}
A diffusion transformer that restores an image larger than its training patches meets two quantities that depend on the image size.
The first is the attention range.
FreeSwim~\cite{freeswim} keeps it at the training scale with a sliding window that is shifted inward at the border, the window that \ours{} uses (\cref{sec:slr}), and SeedVR2~\cite{seedvr2} sets the size of its partitioned windows from a proxy resolution with the number of tokens seen in training.
Unlike partitioned windows, a sliding window is centered on every token, so the image has no window borders.
The second is a condition computed from the image size.
CLEAR~\cite{clear}, which restricts attention to a fixed radius, disables the resolution-aware shifting of the timestep schedule when it extrapolates to larger images in multi-step generation, and rescales its rotary position embedding and attention instead.
FreeSwim scales the attention temperature of its full-attention branch with the number of tokens.
One-step restoration at a fixed time has no schedule to disable.
\ours{} identifies the noise-scale embedding of its backbone as this second quantity and computes it from the window (\cref{eq:wmc}), so that the attention range and the condition stay at their training values together.

\section{Limitations and Future Work}\label{supp:limitations}

{\setlength{\parfillskip}{0pt plus 0.6\linewidth}%
Like other generative super-resolution methods, \ours{} favors perceptual quality, and how to balance it against pixel-level fidelity remains an open question for the field.
Evaluation at ultra-high resolution is a related challenge: the common no-reference metrics were designed and trained on images much smaller than 4K, and Q-Align~\cite{qalign2024wu}, for example, scores the whole image resized to $448\times448$, which keeps about one in 84 of the pixels of a $4096\times4096$ output.
Protocols that judge whole 4K and larger outputs would benefit all methods.
\ours{} builds on one pixel-space diffusion backbone, and extending scale-localized restoration to other pixel-space backbones is a natural next step for future work.\fillend}

\end{document}